\documentclass{article}

\usepackage[margin=1in]{geometry}
\usepackage{times}
\usepackage[round,authoryear]{natbib}

\usepackage[T1]{fontenc}
\usepackage{microtype}
\usepackage{amsmath,amssymb,amsthm,mathtools}
\usepackage{booktabs}
\usepackage{graphicx}
\usepackage{tikz}
\usetikzlibrary{arrows.meta,positioning,calc}
\usepackage{caption}
\usepackage[section]{placeins}
\usepackage{enumitem}
\usepackage{bm}
\usepackage{hyperref}
\usepackage{url}

\newtheorem{theorem}{Theorem}
\newtheorem{proposition}[theorem]{Proposition}

\newtheorem{corollary}[theorem]{Corollary}

\newtheorem{definition}[theorem]{Definition}

\DeclareMathOperator{\Diag}{diag}

\newcommand{\R}{\mathbb R}

\newcommand{\Lloss}{\mathcal L}
\newcommand{\Dphi}{D_{\phi}}
\newcommand{\Dloss}{D_{\mathcal L}}

\newcommand{\wbar}{\overline w}
\newcommand{\Lbar}{\overline{\mathcal L}}
\newcommand{\phibar}{\overline\phi}

\newcommand{\ip}[2]{\left\langle #1,#2\right\rangle}

\newcommand{\asym}{\mathfrak a}
\newcommand{\Sphi}{S_{\phi}}

\title{The Edge of Stability Modifies Non-Euclidean Mirror Descent Geometries}

\author{
    Salah R. Chikhi\\
    University of Oxford\\
    \texttt{salah.chikhi@spet.ox.ac.uk}
}
\date{}

\begin{document}
\maketitle

\begin{abstract}
When training neural networks with large step sizes,
gradient descent typically operates at the edge of
stability (EoS), where the sharpness of the loss remains
close to $2/\eta$ and the loss oscillates while decreasing
over longer timescales. In this paper, we investigate
how the edge of stability affects mirror descent.
We empirically observe that, across a range of mirror
maps and neural network architectures, the largest
eigenvalue of the Hessian preconditioned by the mirror
metric approaches the same threshold $2/\eta$.
We also characterize how the asymmetry of the Bregman
divergence affects descent at large step sizes. 
Our main contribution is the empirical proof of an EoS and the derivation of a central
flow for mirror descent, a differential equation
approximating its time-averaged trajectory. Unlike in
gradient descent, where the oscillations induce an
implicit regularization of the loss, we find that in
mirror descent they also modify the geometry of the
optimizer itself. In particular, for separable mirror
maps, the oscillations can either increase or decrease
the effective learning rate of each coordinate,
depending on the choice of mirror map. Our preliminary
experiments show that the proposed central flow closely
tracks the evolution of the training loss and generalized
sharpness of mirror descent at the edge of stability.
\end{abstract}

\section{Introduction}
\label{sec:introduction}

Full batch gradient descent on neural networks frequently leaves the regime
described by the classical theory of monotone descent. During much of training, the
largest Hessian eigenvalue grows toward the numerical threshold \(2/\eta\),
the iterates oscillate, and the loss may increase on individual steps even
while its local average continues to decrease. This behavior is known as the
\emph{edge of stability} (EoS) \citep{cohen2021eos}. Related phenomena have
since been observed for adaptive, preconditioned, and non-Euclidean methods,
where curvature must be measured in the geometry of the optimizer
\citep{cohen2023adaptiveeos,islamov2026noneuclidean}.

The EoS can induce an implicit curvature regularization. Near a manifold of
minimizers, gradient descent with large step sizes may favor solutions with lower sharpness,
while oscillations along unstable modes generate higher-order forces that
counteract progressive sharpening
\citep{arora2022eos,damian2023selfstabilization}.

\paragraph{Central flows.}
A particularly useful description of EoS dynamics is provided by
\emph{central flows} \citep{cohen2025centralflows}. Rather than approximating
every oscillatory iterate, a central flow models the locally averaged
trajectory and captures the cumulative effect of the oscillations. For
gradient descent, this reveals an effective sharpness regularization.
Extensions to scalar and coordinatewise RMSProp uncover further
optimizer-dependent curvature effects and explain how oscillatory training
can guide adaptive methods toward regions supporting larger effective step
sizes.

Central flows suggest a general approach to optimization with large step sizes: identify
the critical oscillations, average their effect, and derive the resulting
long-term dynamics. Existing theories have primarily studied the forces
generated by these oscillations. For gradient descent and fixed
preconditioning, the geometry is quadratic and remains unchanged along the
trajectory. Adaptive methods introduce an evolving preconditioner through an
auxiliary optimizer state. We study the interaction between EoS oscillations and a
descent geometry that depends directly and nonlinearly on the parameters.

\paragraph{Mirror descent and optimization geometry.}
Mirror descent replaces the Euclidean quadratic geometry by a Bregman
divergence generated by a convex potential \(\phi\). Its geometry can strongly
affect the solutions selected by optimization, inducing different sparsity,
margin, and implicit regularization biases
\citep{gunasekar2018implicit,sun2022margin,sun2023unified,pesme2024mirrorflow}.
Recent works have extended this perspective to neural networks, where mirror
flows can induce markedly different biases in feature learning and in function space
\citep{liang2025mirrorflow,jacobs2026mirrorflow}.

However, existing theory largely describes either the continuous-time mirror
flow or discrete mirror descent under sufficiently small step sizes ensuring
stable descent \citep{azizan2021smd,sun2022margin,sun2023unified}.
We focus on the regime of large step sizes, where discretization is no longer a
small perturbation of mirror flow. We show that mirror descent can instead
operate at the edge of stability, where persistent oscillations modify both
the effective objective and the optimization geometry itself.

\paragraph{Beyond fixed non-Euclidean geometries.}
The EoS has recently been observed beyond gradient descent, including
preconditioned and adaptive methods, SAM, and steepest descent under general
norms \citep{cohen2023adaptiveeos,long2024sam,islamov2026noneuclidean}.
These works establish that stability must be measured in the geometry of the
optimizer. Mirror descent introduces a qualitatively different setting: its
geometry \(M(w)=\nabla^2\phi(w)\) varies directly with the parameters and its
finite-step geometry is generally asymmetric. We show that, at the EoS, this
state dependence creates a feedback in which the oscillations themselves
renormalize the geometry followed by the averaged trajectory.

\begin{figure}[!htbp]
    \centering
    \includegraphics[width=0.92\linewidth,height=0.31\textheight,keepaspectratio]{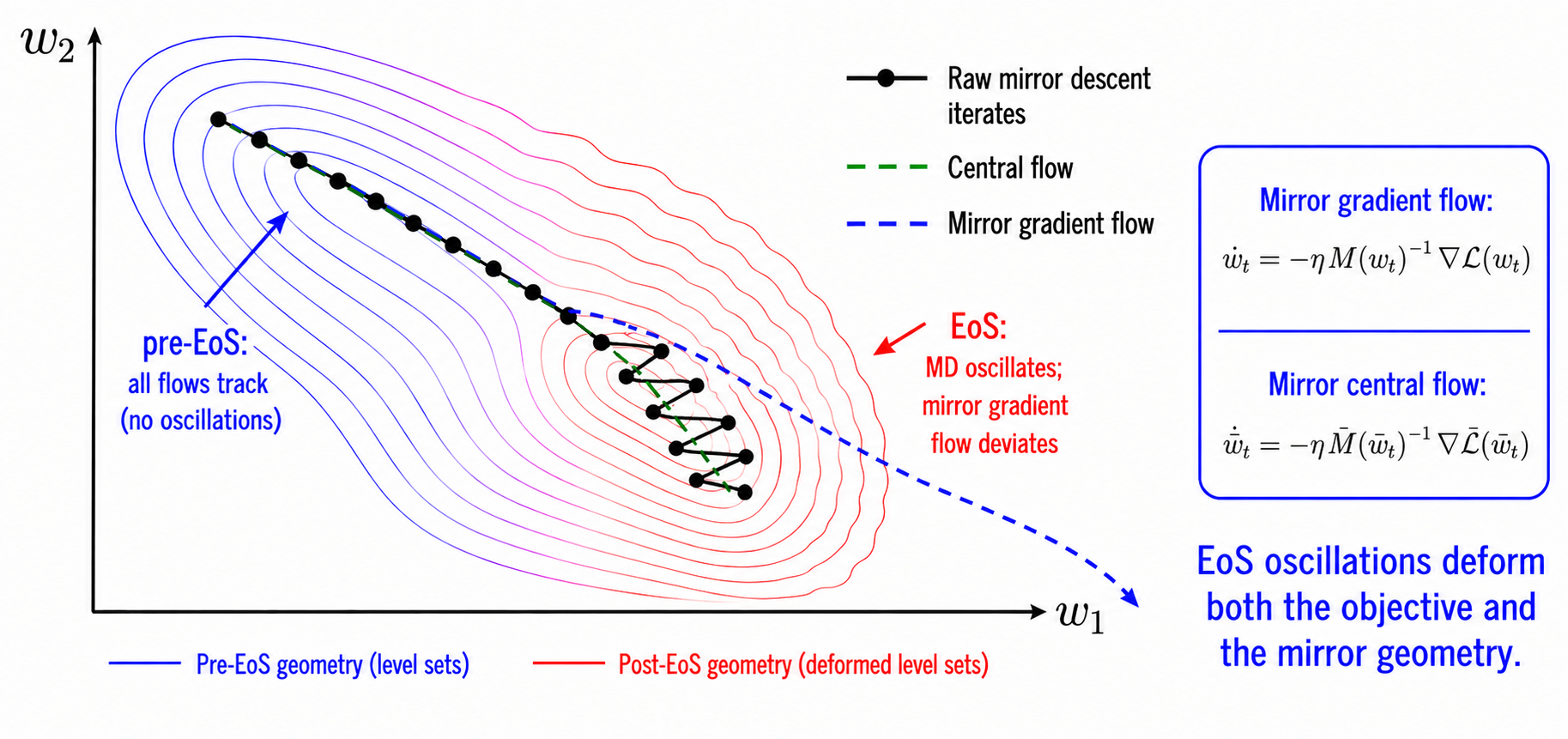}
    \caption{Schematic illustration. Before the EoS, mirror descent, mirror gradient flow, and
    mirror central flow track the same trajectory. Once the discrete iterates
    begin to oscillate, mirror gradient flow deviates, while mirror central
    flow continues to predict the slow evolution of their time average.
     The covariance \(\Sigma\) of the fast oscillations changes
    the local metric from \(M(\bar w)=\nabla^2\phi(\bar w)\) to
    \(\bar M(\bar w)
    =\nabla^2\phi(\bar w)
    +\tfrac12\nabla^4\phi(\bar w)[\Sigma]\).}
    \label{fig:mainfig}
\end{figure}

Our central claim, as exposed in Figure~\ref{fig:mainfig}, is that EoS oscillations can deform the effective mirror geometry
itself. Writing their local covariance as \(\Sigma\), our quasi-static approximation to the averaged dynamics
takes the form
\[
\dot{\bar w}
=
-\eta
\left(M(\bar w)+\tfrac12\nabla^4\phi(\bar w)[\Sigma]\right)^{-1}
\left(\nabla\mathcal L(\bar w)
+\tfrac12\nabla^3\mathcal L(\bar w)[\Sigma]\right).
\]
Thus the EoS renormalizes both the objective and the optimization geometry;
the latter effect vanishes for quadratic mirror maps.

\paragraph{Contributions.}
We (i) document the existence of the edge of stability for mirror descent and derive an identity for descent over a finite step including Bregman asymmetry;
(ii) derive a central flow in which oscillations renormalize both the loss and
the mirror geometry, recovering existing central flows for quadratic maps; and
(iii) empirically illustrate the central flow for the hypentropy mirror map and characterize how
the EoS deforms the coordinatewise effective steps.

\section{Setup and notations}
\label{sec:setup}

Before studying the edge of stability for mirror descent, we introduce the geometry of the method and recall its update equations. Consider the nonconvex optimization problem
\[
\min_{w\in\Omega}\Lloss(w).
\]
We study the fixed mirror map \(\phi:\Omega \subset \mathbb{R}^d\to\R\) where $\Omega$ is an open convex set. We will assume that the loss $\mathcal{L}$ is of class $C^3(\Omega)$ and $\phi$ is of class $C^4(\Omega)$. 
Furthermore, for mirror descent to be well defined, we will use the classic\footnote{See for example \cite{bubeck2015convexoptimizationalgorithmscomplexity}} mirror map assumptions \begin{enumerate}
    \item $\phi$ is strictly convex and $\nabla^2\phi(w)\succ0$ on $\Omega$
    \item $\nabla\phi$ is surjective, that is $\nabla \phi(\Omega) = \mathbb{R}^d$
    \item The gradient of $\phi$ diverges on the boundaries of $\Omega$ that is $\lim_{x \to \partial\Omega} ||\nabla\phi(x)||=+\infty$
\end{enumerate}

We define the Bregman divergence generated by \(\phi\) as $
\Dphi(x,y)
=\phi(x)-\phi(y)-\ip{\nabla\phi(y)}{x-y}.
$
This allows to define, for a step size \(\eta>0\), the mirror descent update
\begin{equation}
\label{eq:md_variational}
 w_{t+1}
 =\arg\min_{w\in\Omega}
 \left\{
 \ip{\nabla\Lloss(w_t)}{w-w_t}
 +\frac1\eta\Dphi(w,w_t)
 \right\}.
\end{equation}
For an interior update, the first-order condition gives the dual recursion
\begin{equation}
\label{eq:md_dual}
\nabla\phi(w_{t+1})
=\nabla\phi(w_t)-\eta\nabla\Lloss(w_t).
\end{equation}

Equivalently, the assumptions on $\phi$ allow us to rewrite this equation in the primal form 
\begin{equation}
    w_{t+1} = (\nabla\phi)^{-1}\left(\nabla\phi(w_t)-\eta\nabla\Lloss(w_t) \right)
\label{eq:md_primal}
\end{equation}

Throughout this paper, we consider mirror descent in a full batch deep learning setting for an arbitrary model architecture. For simplicity, we let \[H(w) = \nabla^2\mathcal{L}(w), \qquad M(w) = \nabla^2\phi(w)\]

We will also be using the notation $\nabla^3F(w)[\Sigma] := \nabla\langle\nabla^2F(w),\Sigma\rangle_F$ where $\langle\cdot, \cdot\rangle_F$ is the Frobenius $L^2$ dot product on the set of square matrices.

The paper is composed of three steps. Section~\ref{sec:eos} documents the edge of stability for mirror descent. Section~\ref{sec:central_flow} derives a central flow equation for mirror descent, empirically illustrates it and interprets the equation. Finally, Section~\ref{sec:eos_rewrites_optimizer} explains, on the specific case of separable mirror maps, how the edge of stability rewrites the mirror descent optimizer.

\section{Mirror descent typically occurs at the edge of stability}
\label{sec:eos}

We first study the discrete dynamics of mirror descent. We define a notion of sharpness adapted to the mirror geometry, relate it to the loss variation over a step, and then show how these quantities evolve during training.

\subsection{Defining the sharpness}\label{sec:sharpness}

To identify the appropriate notion of sharpness for mirror descent, we follow the local stability viewpoint underlying the Edge of Stability literature, whereby the relevant curvature quantity is obtained from the Jacobian of the optimization map \citep{cohen2021eos,noci2024super}.

The relevant stability operator appears most directly in dual coordinates. Setting \[ z_t:=\nabla\phi(w_t), \qquad w_t=\nabla\phi^*(z_t), \] the update becomes \[ z_{t+1} = z_t-\eta\nabla L\!\left(\nabla\phi^*(z_t)\right). \] Its Jacobian is therefore \[ D z_{t+1} = I-\eta H(w_t)M(w_t)^{-1}. \] Since \(H(w_t)M(w_t)^{-1}\) is similar to the symmetric matrix $M(w_t)^{-1/2}H(w_t)M(w_t)^{-1/2}$, its largest eigenvalue determines the frozen upper stability threshold. This motivates the generalized sharpness \[ S_\phi(w) := \lambda_{\max}\!\left( M(w)^{-1}H(w) \right).  \] 

This definition also agrees, to first order, with the Jacobian in the primal coordinates. Differentiating the primal mirror descent update (Equation \ref{eq:md_primal}) with respect to \(w_t\) gives the Jacobian \[ J_t^{\mathrm{primal}} = M(w_{t+1})^{-1} \bigl(M(w_t)-\eta H(w_t)\bigr). \] Whenever the mirror metric varies slowly over one optimization step, \[ M(w_{t+1})\simeq M(w_t), \] and hence \[ J_t^{\mathrm{primal}} \simeq I-\eta M(w_t)^{-1}H(w_t), \] which has the same spectrum as the linearization in dual coordinates. Thus, in both coordinate systems, the local stability threshold is governed by \(S_\phi\)\footnote{Another way of justifying this definition is to notice that mirror descent is, up to error $O(||w_{t+1}-w_{t}||^2)$, simply preconditioned gradient descent with preconditioner $\nabla^2\phi(w_t)$. When neglecting the error term, for example near convergence, standard EoS theory suggests to use sharpness $\lambda_{\text{max}}(M(w)^{-1}H(w))$}. Since the critical oscillatory mode corresponds to an eigenvalue \(-1\) of the jacobian, the edge of stability is given by \[ 1-\eta S_\phi(w_t)= -1, \qquad \text{i.e.  } \ \  S_\phi(w_t)= \frac{2}{\eta}.  \] with the frozen upper stability region being $S_\phi(w_t) \le \frac{2}{\eta}$ (negative generalized eigenvalues may also yield unstable modes). As a sanity check, the Euclidean mirror map \(\phi(w)=\frac12\|w\|_2^2\), corresponds to gradient descent and this reduces to the standard sharpness \[ S_\phi(w)=\lambda_{\max}(H(w)). \]

We provide a more thorough table of sharpness computations for typical mirror maps in Appendix~\ref{app:sharpness_maps}.
\subsection{Descent and Bregman asymmetry}

Having identified the local curvature governing stability, we now turn to the curvature experienced along a finite mirror descent step. The generalized sharpness is an infinitesimal worst-case quantity, whereas the actual update follows a specific finite displacement. This motivates the Bregman directional ratio

\begin{definition}[Bregman directional ratio]
\label{def:dir_ratio}
For \(y\neq w\), define
\begin{equation}
\label{eq:dir_ratio}
D_{\phi}^{\mathrm{dir}}(w,y)
:=\frac{\Dloss(y,w)}{\Dphi(y,w)} = 
\frac{
\displaystyle \int_0^1 (1-t)\,(y-w)^\top
H\!\bigl(w+t(y-w)\bigr)
(y-w)\,dt
}{
\displaystyle \int_0^1 (1-t)\,(y-w)^\top
M\!\bigl(w+t(y-w)\bigr)
(y-w)\,dt
}
\end{equation}

\end{definition}

This is the analogue in mirror geometry of directional smoothness \citep{mishkin2024directional, islamov2026noneuclidean}. For example, if $\phi(x) = \frac{1}{2}||x||^2$ where $||\cdot||$ is a euclidean norm, then $D_{\phi}(x,y) = \frac{1}{2}||x-y||^2$ which yields their directional smoothness metric. 
The Bregman directional ratio plays a pointwise analogous role of the sharpness. Together with the asymmetry correction, it indicates whether the loss is decreasing or not at a given step.

\begin{theorem}[Loss variation over one step]
\label{thm:one_step}
Let \(w_{t+1}\neq w_t\) be generated by mirror descent. Then
\begin{equation}
\label{eq:one_step}
\Lloss(w_{t+1})-\Lloss(w_t)
=
\left[
D_{\phi}^{\mathrm{dir}}(w_t,w_{t+1})
-\left(\frac2\eta+\asym_{\eta}(\phi;w_t,w_{t+1})\right)
\right]
\Dphi(w_{t+1},w_t).
\end{equation}
where $\displaystyle \asym_{\eta}(\phi;w,y)
:=\frac1\eta
\left(
\frac{\Dphi(w,y)}{\Dphi(y,w)}-1
\right).$

Hence, for a nonzero step,
\begin{equation}
\label{eq:exact_descent}
\Lloss(w_{t+1})\le\Lloss(w_t)
\quad\Longleftrightarrow\quad
D_{\phi}^{\mathrm{dir}}(w_t,w_{t+1})
\le
\frac2\eta+\asym_{\eta}(\phi;w_t,w_{t+1}).
\end{equation}
\end{theorem}

The correction \(\asym_\eta\) is absent for symmetric finite-step displacement costs; in particular, it vanishes for quadratic mirror maps.
We analyze it further in Appendix~\ref{app:asymmetry} and find it empirically
small relative to \(2/\eta\) for most architectures and the maps considered here.

\begin{figure}[!htbp]
    \centering
    \includegraphics[width=\linewidth,height=0.40\textheight,keepaspectratio]{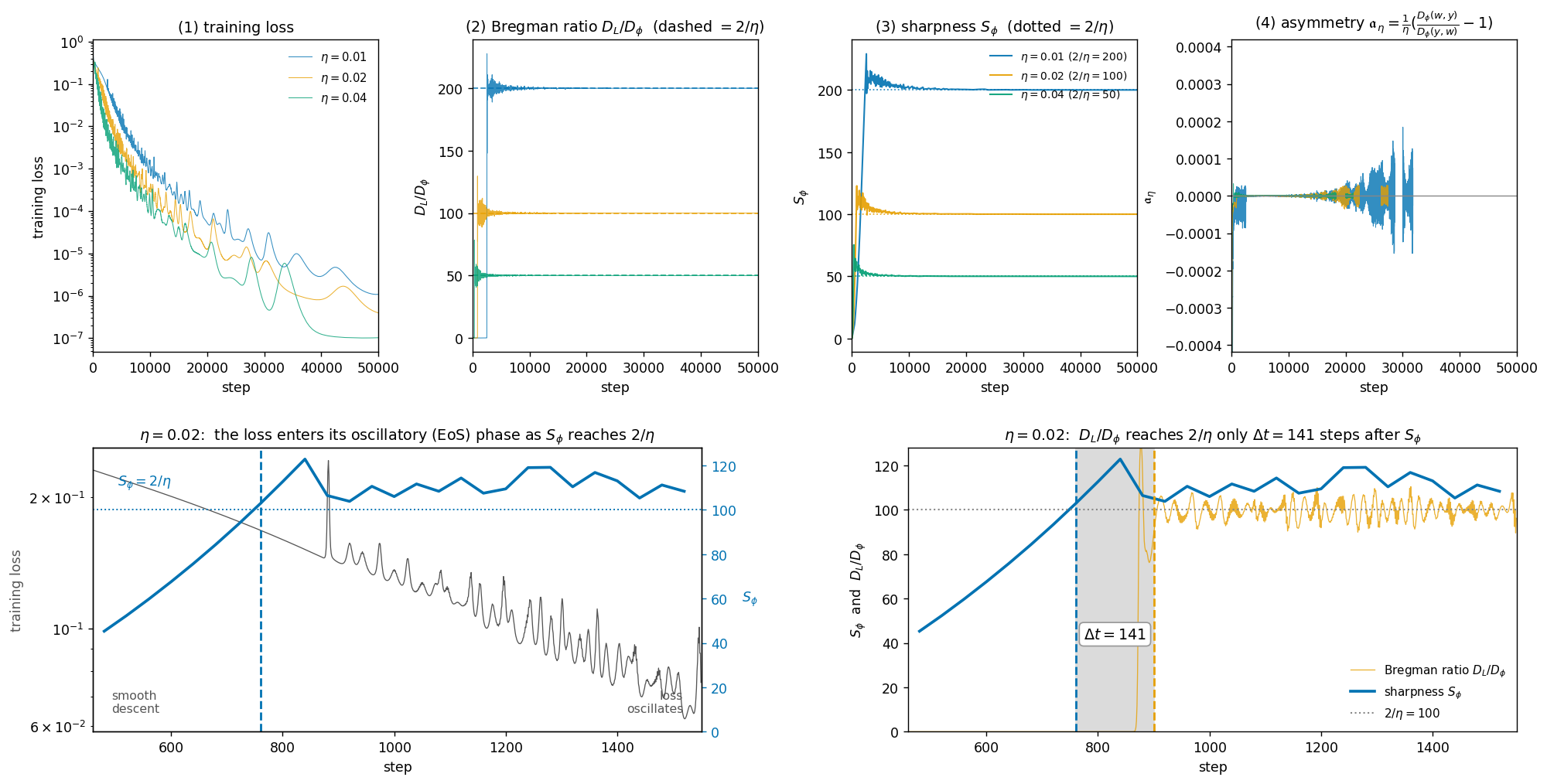}
    \caption{
Edge of stability for mirror descent with the cosh mirror map on an MLP trained on CIFAR-10.
\textbf{Top:} for several learning rates \(\eta\), the generalized sharpness
\(S_\phi\) rapidly rises to and remains close to the stability threshold
\(2/\eta\), while the Bregman directional ratio \(D_{\mathcal L}/D_\phi\)
converges to the same value and the Bregman asymmetry correction remains
negligible in comparison.
\textbf{Bottom left:} for \(\eta=0.02\), the training loss begins to oscillate
as \(S_\phi\) reaches \(2/\eta\), marking the onset of the EoS regime.
\textbf{Bottom right:} the Bregman directional ratio reaches \(2/\eta\) only
after the generalized sharpness, with a delay of \(141\) optimization steps,
consistent with sharpness acting as the local stability indicator while the
directional ratio measures the curvature encountered by the finite update.
}
    \label{fig:eoscosh}
\end{figure}

Figure~\ref{fig:eoscosh} shows the existence of the edge of stability for mirror descent: the sharpness increases before reaching $2/\eta$. At that point, the Bregman ratio follows to $2/\eta$ and the loss starts oscillating. Notably, the asymmetry $\asym_\eta$ is considerably small compared to $2/\eta$ which is consistent with the Bregman ratio reaching $2/\eta$. We provide extensive evidence of the existence of this phenomenon across architectures and mirror maps in Appendix~\ref{app:experiments}

\subsection{Sharpness and descent}

The experiments suggest a close relation between $S_\phi$ and $D_\phi^{\mathrm{dir}}$. We now explain how the two quantities are related. Similarly to \cite{islamov2026noneuclidean}, the Bregman directional ratio is bounded by the largest Bregman sharpness encountered along the actual step.

\begin{proposition}[Pathwise Bregman sharpness bound]
\label{prop:pathwise}
For every nonzero step from \(w_t\) to \(w_{t+1}\),
\begin{equation}
\label{eq:pathwise}
D_{\phi}^{\mathrm{dir}}(w_t,w_{t+1})
\le
\sup_{z\in[w_t,w_{t+1}]}\Sphi(z).
\end{equation}
\end{proposition}

In particular, when $H$ and $M$ vary mildly over one step, this inequality can be rewritten as \[D_{\phi}^{\mathrm{dir}}(w_t,w_{t+1})
\lessapprox
\Sphi(w_t).\]

Hence, as long as $\sup_{z\in[w_t,w_{t+1}]}S_\phi(z)$ is at most $2/\eta+\asym_\eta(\phi;w_t,w_{t+1})$, Theorem~\ref{thm:one_step} shows that the loss decreases monotonically along that step. In our experiments, the sharpness rises to $2/\eta$ by the classic sharpening effect; once it reaches $2/\eta$ the Bregman directional ratio follows to $2/\eta$ and the loss starts oscillating. This is the edge of stability which we observe for mirror descent across mirror maps and model architectures (see Figure~\ref{fig:eoscosh} and Appendix~\ref{app:experiments}).

\section{A central flow for mirror descent}
\label{sec:central_flow}

Having observed the EoS for mirror descent, we now study the evolution of the iterates in this oscillatory regime. In this section we derive a central flow equation for mirror descent. Importantly and similarly to the original central flow article~\cite{cohen2025centralflows}, we use approximations to obtain the desired equation. Making the computations behind these results rigorous is an interesting direction but is out of the scope of this paper. The empirical results illustrate our derivations a posteriori.

\subsection{Local averaging ansatz}

At the EoS, we model the iterates as a sum of a smooth flow and an oscillating variable with zero mean
\begin{equation}
\label{eq:decomp}
w_t=\wbar_t+\delta_t,
\qquad
\mathbb{E}[\delta_t]=0,
\qquad
\mathbb{E}[\delta_t\delta_t^\top]=\Sigma_t.
\end{equation}
Here \(\mathbb{E}\) denotes an average over a window that is long compared with the fast oscillation and short compared with the drift of \(\wbar_t\). Though $\delta_t$ is a complex quantity, \cite{cohen2025centralflows} have shown that it is possible to track the smooth $\bar{w}_t$ for gradient descent and RMSProp. We now show that it is possible to do so for mirror descent and use it to show that the EoS rewrites the optimizer.

\subsection{The central flow equation}

With this decomposition, we can study the evolution of the mean iterate by averaging the dual update. We start from the dual mirror descent equation
\[
\nabla\phi(w_{t+1})-\nabla\phi(w_t)
=
-\eta\nabla\mathcal L(w_t).
\]

After averaging the fast oscillations and passing to the slow-time interpolation,
\[
\frac{d}{dt}\,
\mathbb E[\nabla\phi(w_t)]
\simeq
-\eta\,\mathbb E[\nabla\mathcal L(w_t)].
\]

The second-order expansions give
\[
\mathbb E[\nabla\mathcal L(w_t)]
\simeq
\nabla\mathcal L(\bar w_t)
+
\frac12\nabla^3\mathcal L(\bar w_t)[\Sigma_t], \qquad \mathbb E[\nabla\phi(w_t)]
\simeq
\nabla\phi(\bar w_t)
+
\frac12\nabla^3\phi(\bar w_t)[\Sigma_t] 
\]

Under the quasi-static covariance approximation (neglecting the term $\tfrac12\nabla^3\phi(\bar w_t)[\dot\Sigma_t]$ in the averaged equation; see Appendix~\ref{app:proofs}), assuming the effective metric is positive definite, this yields \[
\dot{\wbar}_t
=
-\eta
\left(\nabla^2\phibar_t(\wbar_t)\right)^{-1}
\nabla\Lbar_t(\wbar_t).
\]

where \[\bar{\mathcal L}_t(w)
=
\mathcal L(w)
+
\frac12\langle\nabla^2\mathcal L(w),\Sigma_t\rangle
 \qquad
\bar\phi_t(w)
=
\phi(w)
+
\frac12\langle\nabla^2\phi(w),\Sigma_t\rangle.
\]

Equivalently, \[
\dot{\wbar}_t
=
-\eta
\left(
\nabla^2\phi(\wbar_t)
+\frac12\nabla^4\phi(\wbar_t)[\Sigma_t]
\right)^{-1}
\left(
\nabla\mathcal{L}(\wbar_t)
+\frac12\nabla^3\mathcal{L}(\wbar_t)[\Sigma_t]
\right).
\]

Notice that for $\phi(w) = \frac{1}{2}||w||^2$, i.e. gradient descent, we recover the central flow equation of \cite{cohen2025centralflows}. 

Crucially, as opposed to classical central flow, we observe a new term $\frac{1}{2}\nabla^4\phi(\bar{w}_t)[\Sigma_t]$. While classical central flow shows that the central flow for gradient descent renormalizes the loss to account for the sharpness, the EoS for mirror descent renormalizes both the loss and the descent geometry. In other words, the edge of stability implicitly \emph{redesigns the optimizer itself}. This effect is further studied for separable mirror maps in Section~\ref{sec:eos_rewrites_optimizer}.

\paragraph{The case of the simple eigenvalue at the edge.}
A particularly enlightening case to understand the central flow equation is when there is only a single eigenvalue at the EoS. Let \(v_t\) denote the corresponding generalized eigenvector, normalized such that
\[
H(\bar w_t)v_t
=
\frac{2}{\eta}M(\bar w_t)v_t,
\qquad
v_t^\top M(\bar w_t)v_t=1.
\]
Assuming that the oscillations are concentrated along this critical direction, their covariance takes the rank-one form
\[
\Sigma_t
=
\sigma^2(t)\,v_t v_t^\top,
\]
where \(\sigma^2(t)\) measures the intensity of the EoS oscillation. The central flow then becomes
\[
\dot{\bar w}_t
=
-\eta\,\bar M_t^{-1}
\left(
\nabla\mathcal L(\bar w_t)
+
\frac{\sigma^2(t)}{2}
\nabla^3\mathcal L(\bar w_t)[v_t,v_t]
\right), \qquad \bar M_t
:=
M(\bar w_t)
+
\frac{\sigma^2(t)}{2}
\nabla^4\phi(\bar w_t)[v_t,v_t].
\]

This expression can be related directly to the generalized sharpness. For a simple generalized eigenvalue, the envelope theorem gives, at the edge,
\[
\nabla S_\phi(\bar w_t)
=
\nabla^3\mathcal L(\bar w_t)[v_t,v_t]
-
\frac{2}{\eta}
\nabla^3\phi(\bar w_t)[v_t,v_t].
\]

Thus, the rank-one flow can be written
\[
\dot{\bar w}_t=-\eta\bar M_t^{-1}
\nabla\mathcal L_{\rm eff,t}(\bar w_t),
\qquad
\mathcal L_{\rm eff,t}
=
\mathcal L
+\frac{\sigma^2(t)}2S_\phi
+\frac{\sigma^2(t)}{\eta}v_t^\top Mv_t.
\]

This representation makes the mechanism behind the central flow explicit.
The first term in \(\mathcal L_{\mathrm{eff},t}\) is the original optimization
objective. The second is an implicit generalized sharpness penalty whose
strength is proportional to the oscillation variance \(\sigma^2(t)\).
The third term is specific to mirror descent. In this expression, $v_t$ and $\sigma^2(t)$ are frozen when taking the gradient at $\bar w_t$. Simultaneously,
\(
M\mapsto\bar M_t=M+\frac{\sigma^2(t)}2\nabla^4\phi[v_t,v_t]
\),
so the oscillation modifies both the effective objective and the geometry.

More generally, the central flow update, under a few assumptions, can be summarized as a projected descent in the EoS renormalized mirror geometry. We discuss this property in Appendix~\ref{app:projection}.

\begin{figure}[!htbp]
    \centering
    \includegraphics[width=\linewidth,height=0.30\textheight,keepaspectratio]{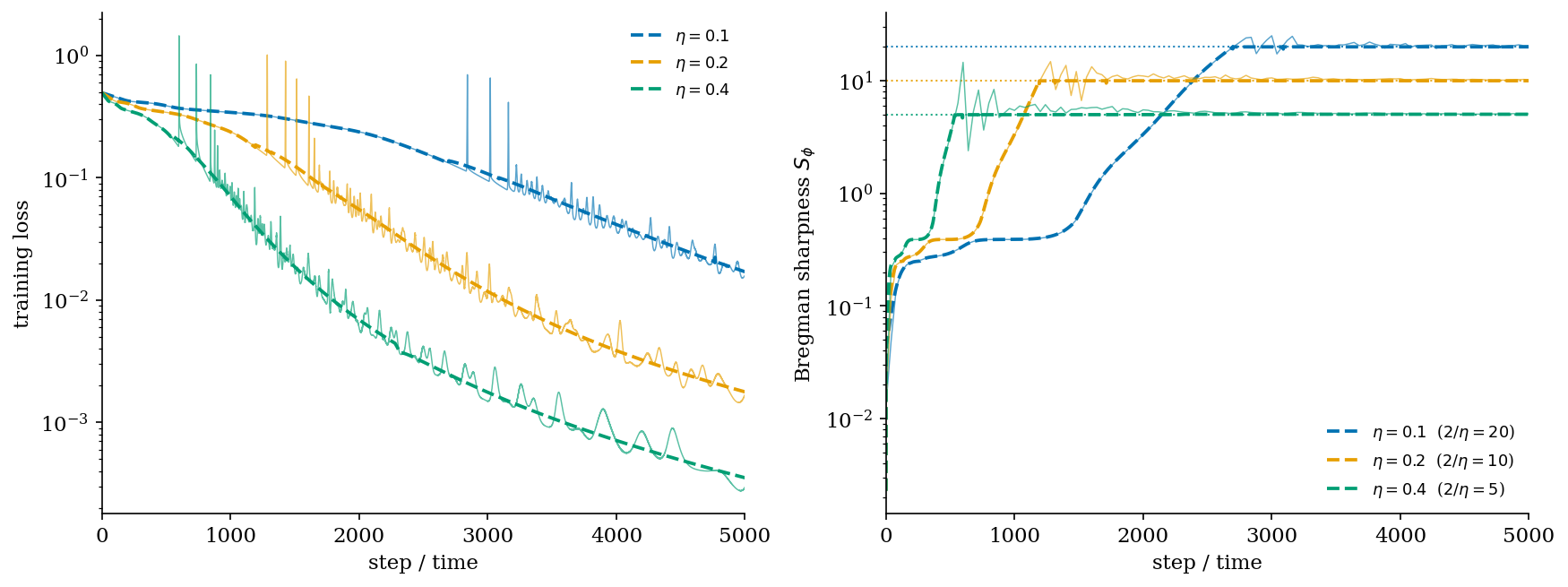}
    \caption{
Mirror descent versus the proposed central flow for the hypentropy mirror map
(\(\beta=10^{-5}\)) on a CNN trained on 4-class CIFAR-10 with MSE loss.
Solid curves show the discrete mirror descent iterates, while dashed curves
show the central flow prediction.
\textbf{Left:} across learning rates \(\eta\in\{0.1,0.2,0.4\}\), the central
flow closely tracks the slowly varying training loss despite the increasingly
pronounced oscillations of mirror descent at large step sizes.
\textbf{Right:} it also accurately captures the evolution of the generalized
sharpness \(S_\phi\), including its saturation near the corresponding
edge of stability threshold \(2/\eta\).
Together, these curves illustrate the agreement between the central flow prediction and these two observables of mirror descent with large step sizes.
}
    \label{fig:cnnmcf}
\end{figure}

Figure~\ref{fig:cnnmcf} shows that central flow appropriately tracks the loss and Bregman sharpness for mirror descent.

\subsection{Recovering the covariance}
\label{sec:covariance}

The central flow equation depends on $\Sigma_t$. To obtain a flow that can be simulated independently of the discrete iterates, we must determine this covariance. The covariance \(\Sigma_t\) is determined by marginal stability, following the central flow construction of \citet{cohen2025centralflows}. Let
\[
P(w):=\frac1\eta M(w),
\qquad
A(w):=2P(w)-H(w),
\qquad
\mathcal U(w):=\ker A(w).
\]
At the EoS, we model the oscillation covariance through the complementarity condition
\[
0\preceq\Sigma_t\perp A(\bar w_t)\succeq0.
\]
Here \(X\perp Y\) means \(\langle X,Y\rangle_F=0\). Thus, the above notation simultaneously imposes
\[
\Sigma_t\succeq0,\qquad A(\bar w_t)\succeq0,\qquad
\langle\Sigma_t,A(\bar w_t)\rangle_F=0.
\]
The first condition follows from \(\Sigma_t\) being a covariance matrix, while the second keeps the averaged trajectory inside the frozen stable region. The orthogonality condition encodes the EoS ansatz: stable modes have decaying oscillations, so persistent oscillation energy can only be carried by marginal modes. Equivalently,
\[
\operatorname{Range}(\Sigma_t)\subseteq\ker A(\bar w_t)=\mathcal U(\bar w_t).
\]

 and their amplitude is selected so that active modes remain marginal:
\[
0\preceq\Sigma_t
\perp
\dot A(\bar w_t)
\succeq_{\mathcal U(\bar w_t)}0.
\]

This complementarity condition determines \(\Sigma_t\) self-consistently, whenever a solution exists. Solving this semidefinite complementarity problem is generally much harder than the one encountered in the classic central flow for gradient descent. We explain how to algorithmically recover the covariance matrix in Appendix~\ref{app:covariance}.

\section{The Edge of Stability Rewrites the Optimizer}
\label{sec:eos_rewrites_optimizer}

We have seen that the central flow modifies both the loss and the mirror potential. We now study what the change in the mirror potential means for the effective step taken in each coordinate. The mirror map does more than define a distance between iterates: it
determines how gradients are converted into motion in parameter space. For a
separable mirror map
\[
\phi(w)=\sum_{i=1}^d \psi(w_i),
\]
mirror flow takes the coordinatewise form
\[
\dot w_i
=
-\frac{\eta}{\psi''(w_i)}
\nabla_i\mathcal L(w).
\]
It is therefore natural to interpret
\[
\eta_i^\phi(w_i)
:=
\frac{\eta}{\psi''(w_i)}
\]
as the effective learning rate prescribed by the mirror geometry in
coordinate \(i\). For a general mirror map, one must consider the 
preconditioning operator. We focus on separable maps because of how ubiquitous they are and since they allow an easy interpretation of the change of optimizer at the edge of stability. Projecting the central flow equation in direction $i$ indeed yields the effective step

\begin{equation}
\bar\eta^\phi_{t,i}
=
\eta_i^\phi(\bar w_{t,i})
\left[
1+
\frac12
\frac{\psi''''(\bar w_{t,i})}
     {\psi''(\bar w_{t,i})}
\Sigma_{t,ii}
\right]^{-1}.
\label{eq:eos_lr_factorization}
\end{equation}

Thus the EoS does not create an adaptive step-size structure from scratch.
Rather, it \emph{deforms the state-dependent step size profile already
prescribed by the mirror map}. The direction and magnitude of this
deformation are controlled by the higher-order geometry through
\(\psi''''/\psi''\). Throughout this discussion, we consider the regime in
which the second-order effective metric remains positive definite.

\subsection{Damping at the EoS}

For some mirror maps, the geometric correction reduces the effective step. 
Two simple examples illustrate the resulting damping mechanism:
\[
\renewcommand{\arraystretch}{1.45}
\begin{array}{c|c|c}
\textbf{Mirror map} & \textbf{Native step} & \textbf{EoS step}\\
\hline
\rule{0pt}{3ex}
\displaystyle
\psi(u)=\frac{\mu}{2}u^2+\frac{\gamma}{4s^2}u^4
&
\displaystyle
\eta_i^\phi(w_i)=\frac{\eta}{\mu+3\gamma w_i^2/s^2}
&
\displaystyle
\bar\eta^\phi_{t,i}
=
\frac{\eta}
{\mu+\frac{3\gamma}{s^2}(\bar w_{t,i}^2+\Sigma_{t,ii})}
\\
\displaystyle
\psi(u)=s^2\!\left(\cosh(u/s)-1\right)
&
\displaystyle
\eta_i^\phi(w_i)=\frac{\eta}{\cosh(w_i/s)}
&
\displaystyle
\bar\eta^\phi_{t,i}
=
\frac{\eta_i^\phi(\bar w_{t,i})}
{1+\Sigma_{t,ii}/(2s^2)}
\end{array}
\]
In both cases, oscillation energy reduces the corresponding effective step.
For the quartic map, the EoS simply replaces
\(
\bar w_{t,i}^2
\)
by the oscillatory second moment
\(
\bar w_{t,i}^2+\Sigma_{t,ii}
=
\mathbb E[w_{t,i}^2]
\).
For cosh, the native dependence on parameter magnitude and the EoS correction
are distinct: the latter selectively damps coordinates carrying larger
oscillation energy. More generally, whenever \(\psi''''\ge0\),
\[
\bar\eta^\phi_{t,i}\le\eta_i^\phi(\bar w_{t,i}),
\]
corresponding to a damping of the effective coordinatewise learning rate.

\subsection{Damping and amplification for different geometries}

The sign of the correction can also depend on the coordinate itself. To illustrate this, consider first the binary entropy
geometry used for neural network quantization \citep{ajanthan2021quantization},
\[
\psi_\beta(u)
=
\frac{(1+u)\log(1+u)+(1-u)\log(1-u)}{2\beta},
\qquad
\eta_i^\phi(w_i)=\eta\beta(1-w_i^2).
\]
The native step vanishes as \(w_i\to\pm1\), making weights close to the
quantized states increasingly difficult to move away from. At the EoS,
\[
\frac{\bar\eta^\phi_{t,i}}{\eta_i^\phi(\bar w_{t,i})}
=
\left[
1+\Sigma_{t,ii}
\frac{1+3\bar w_{t,i}^2}{(1-\bar w_{t,i}^2)^2}
\right]^{-1}\leq 1,
\]
so the geometric correction further reduces the effective step when $\Sigma_{t,ii}>0$.

Hypentropy can exhibit the opposite behavior \citep{ghai2020hypentropy,pesme2024mirrorflow}:
\[
\psi_\beta(u)
=
u\,\operatorname{arsinh}(u/\beta)-\sqrt{u^2+\beta^2},
\qquad
\eta_i^\phi(w_i)=\eta\sqrt{w_i^2+\beta^2},
\]
the native step is smallest around zero, heuristically making small weights
more ``sticky'', consistently with its known sparsity-promoting behavior.
However,
\[
\frac{\bar\eta^\phi_{t,i}}{\eta_i^\phi(\bar w_{t,i})}
=
\left[
1+\frac{\Sigma_{t,ii}}{2}
\frac{2\bar w_{t,i}^2-\beta^2}
     {(\bar w_{t,i}^2+\beta^2)^2}
\right]^{-1},
\]
For $\Sigma_{t,ii}>0$ and a positive effective metric, $\bar\eta^\phi_{t,i}>\eta_i^\phi$ if and only if $|\bar w_{t,i}|<\beta/\sqrt2$. The geometric correction can therefore increase the effective learning rate near zero.

The \(p\)-geometry makes this interaction particularly transparent. For the
idealized map
\[
\psi_p(u)=\frac1p|u|^p,
\qquad
\eta_i^\phi(w_i)=\frac{\eta}{p-1}|w_i|^{2-p},
\]
away from \(w_i=0\),
\[\frac{\bar\eta^\phi_{t,i}}{\eta_i^\phi(\bar w_{t,i})}
=
\left[
1+\frac{(p-2)(p-3)}{2}
\frac{\Sigma_{t,ii}}{\bar w_{t,i}^2}
\right]^{-1}.
\]
Hence the geometric EoS correction damps for \(1<p<2\), vanishes at \(p=2\),
amplifies steps for \(2<p<3\), vanishes at \(p=3\) away from zero, and damps again for \(p>3\).

\section{Conclusion}
We have studied the edge of stability for mirror descent, 
both through its discrete dynamics and through the 
derivation of a central flow. Our analysis reveals that 
EoS oscillations do not merely induce an implicit 
regularization of the objective, but also modify the 
effective geometry of the optimizer. For separable mirror 
maps, this geometric deformation translates into a 
coordinatewise damping or amplification of the effective 
learning rates, depending on the higher-order derivatives 
of the mirror potential. This effect is absent for 
quadratic mirror maps and is therefore specific to 
nonlinear mirror geometries. \\

Our preliminary experiments support the proposed central 
flow as a description of the slowly evolving loss and 
generalized sharpness of mirror descent at the EoS. 
Establishing rigorous approximation guarantees for this 
flow and understanding how the induced geometric 
deformation affects the implicit bias of mirror descent 
are natural directions for future research.

\paragraph{Concurrent work.}
The results of this manuscript were obtained independently, well before
the public release of the concurrent work of \citet{wang2026mirrordescent},
which came to our attention during the preparation of this manuscript.
They also study the edge of stability for mirror descent, introduce an
equivalent notion of generalized sharpness, and derive a central flow in dual
coordinates. Our approach instead models the locally averaged primal iterates
and emphasizes how the oscillation covariance renormalizes the effective
mirror geometry, leading to a geometry-dependent damping or amplification of
coordinatewise learning rates.

\appendix

\section{Further experiments}\label{app:experiments}

To complement Figure~\ref{fig:eoscosh}, we report the same measurements for other mirror maps and architectures. We now provide broad empirical evidence that the Edge of Stability occurs across multiple mirror geometries and architectures. We consider four nonquadratic mirror maps (tanh, hypentropy, smoothed $\ell_p$, and cosh) together with a diverse set of architectures including MLPs, CNNs, ResNets and ViTs.

For each setting, we monitor four quantities throughout training: the training loss, the generalized sharpness, the Bregman directional ratio, and the asymmetry correction $\asym_\eta(\phi;w_t,w_{t+1})$ from Theorem~\ref{thm:one_step}.
Across mirror maps and architectures, we consistently observe the same qualitative picture: the generalized sharpness increases during training until it approaches the stability boundary $2/\eta$, at which point the iterates enter an oscillatory regime and the loss ceases to decrease monotonically. The Bregman directional ratio follows the generalized sharpness toward the same scale, while the asymmetry correction remains small relative to $2/\eta$ in the regimes considered.

The following plots collect these trajectories across the different combinations of mirror maps and architectures. The purpose of this sweep is not to compare the geometries quantitatively, but to establish the robustness of the phenomenon: despite substantial differences in both the parameterization of the mirror geometry and the underlying neural-network architecture, mirror descent repeatedly operates at the EoS.
This provides empirical support for the generalized sharpness introduced in Section~\ref{sec:sharpness} as the relevant local stability quantity for mirror descent with large step sizes.

\clearpage
\begin{center}
\textbf{Multilayer Perceptron, Tanh activations, MSE Loss}\par\medskip
\includegraphics[width=0.88\linewidth,height=0.445\textheight,keepaspectratio]{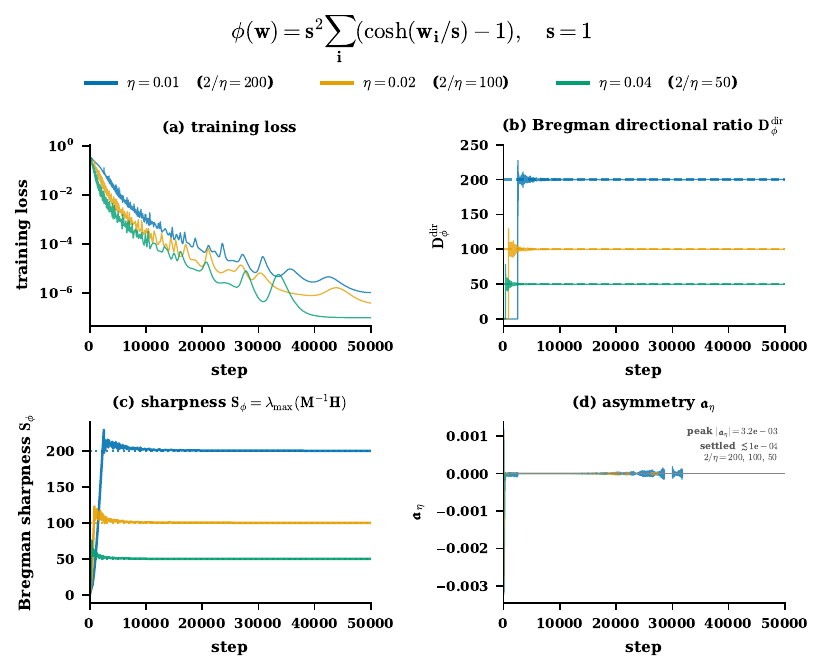}\par
\medskip
\includegraphics[width=0.88\linewidth,height=0.445\textheight,keepaspectratio]{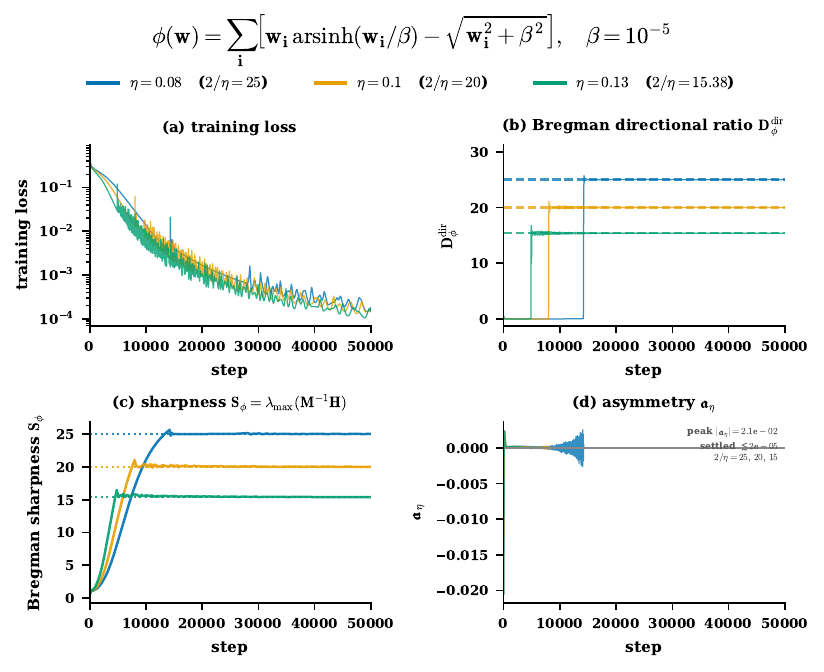}\par
\end{center}
\clearpage
\begin{center}
\textbf{Multilayer Perceptron, Tanh activations, MSE Loss} (continued)\par\medskip
\includegraphics[width=0.88\linewidth,height=0.445\textheight,keepaspectratio]{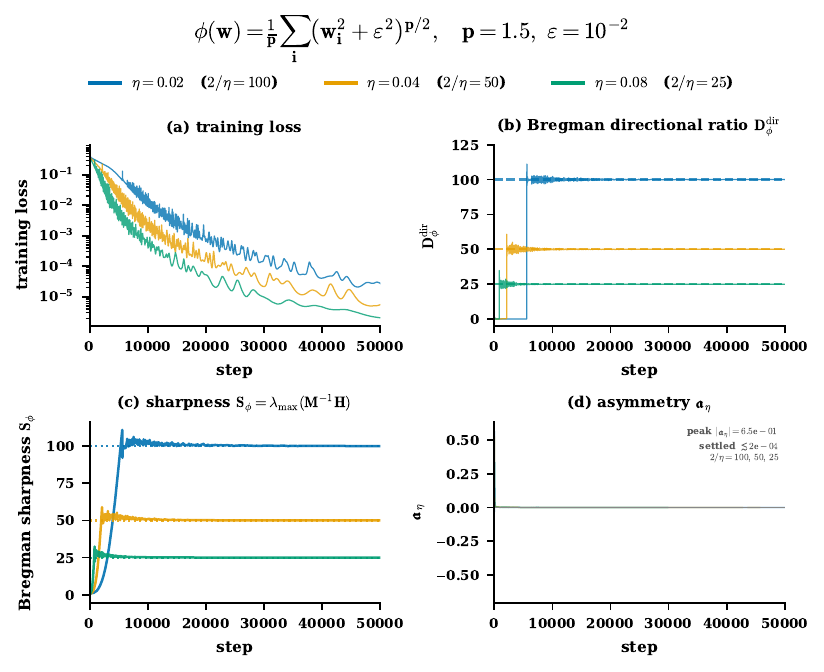}\par
\medskip
\includegraphics[width=0.88\linewidth,height=0.445\textheight,keepaspectratio]{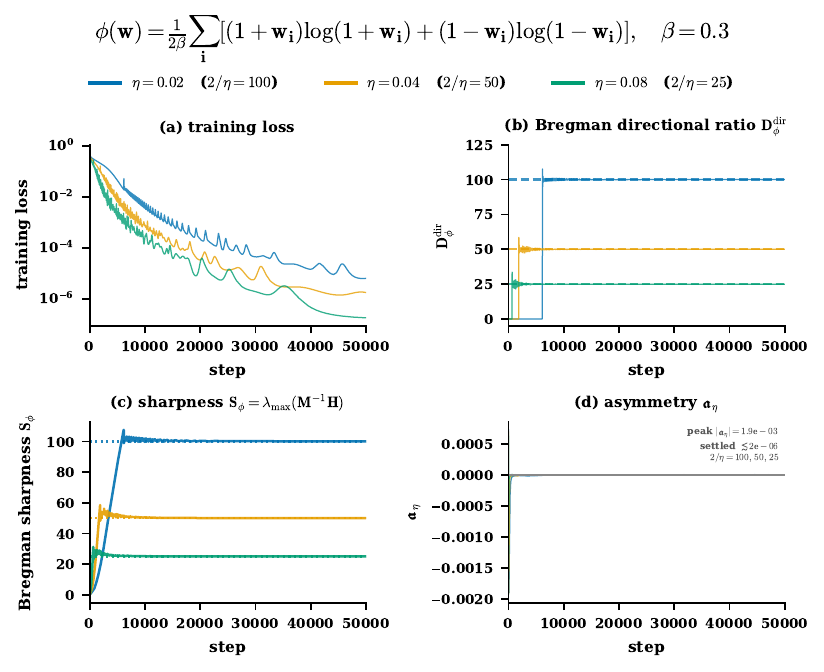}\par
\end{center}
\clearpage
\begin{center}
\textbf{Convolutional Neural Network, ReLU activations, MSE Loss}\par\medskip
\includegraphics[width=0.88\linewidth,height=0.445\textheight,keepaspectratio]{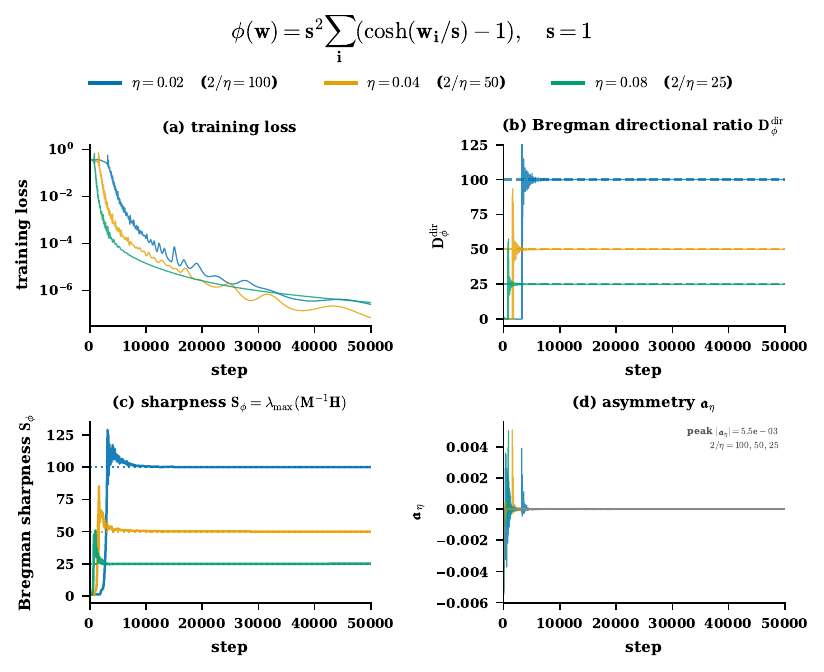}\par
\medskip
\includegraphics[width=0.88\linewidth,height=0.445\textheight,keepaspectratio]{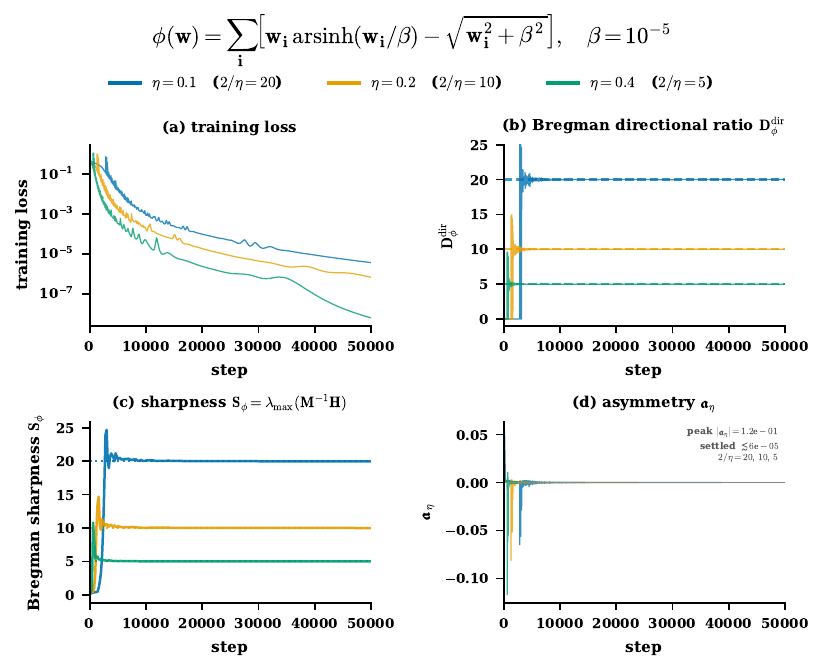}\par
\end{center}
\clearpage
\begin{center}
\textbf{Convolutional Neural Network, ReLU activations, MSE Loss} (continued)\par\medskip
\includegraphics[width=0.88\linewidth,height=0.445\textheight,keepaspectratio]{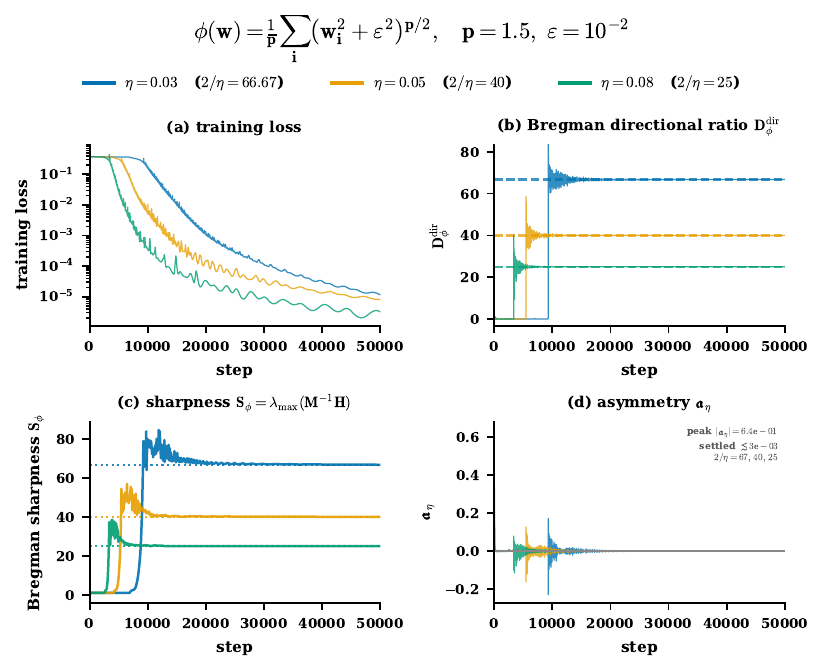}\par
\medskip
\includegraphics[width=0.88\linewidth,height=0.445\textheight,keepaspectratio]{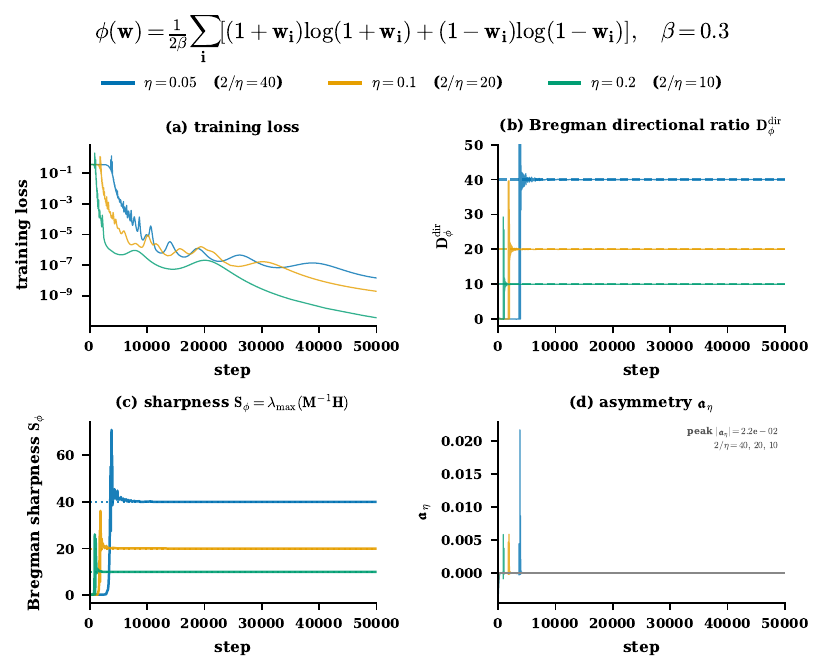}\par
\end{center}
\clearpage
\begin{center}
\textbf{ViT, MSE Loss}\par\medskip
\includegraphics[width=0.88\linewidth,height=0.445\textheight,keepaspectratio]{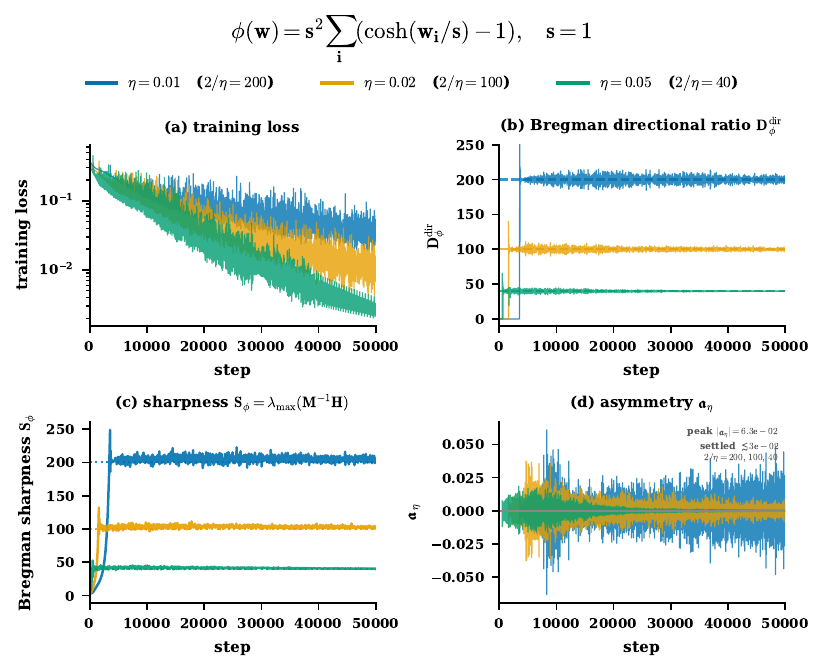}\par
\medskip
\includegraphics[width=0.88\linewidth,height=0.445\textheight,keepaspectratio]{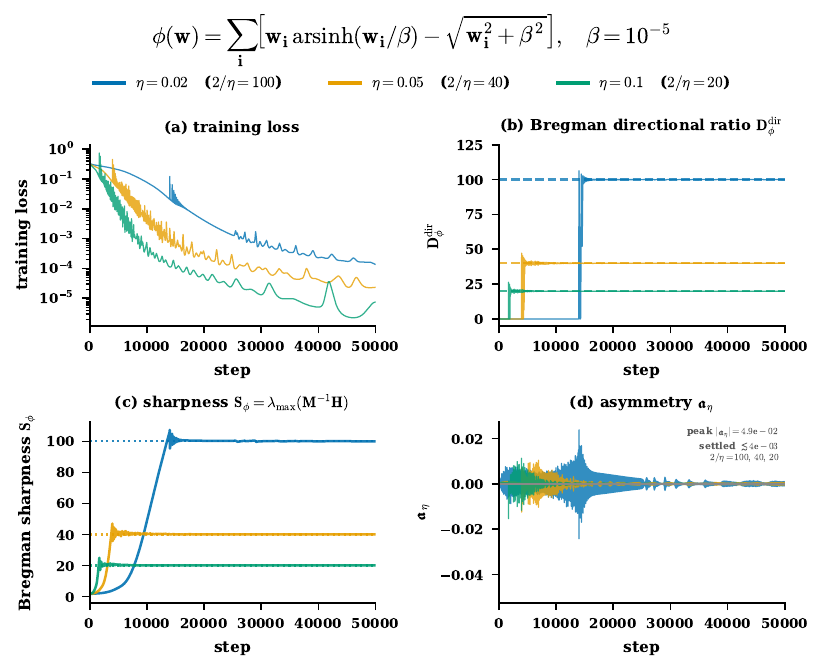}\par
\end{center}
\clearpage
\begin{center}
\textbf{ViT, MSE Loss} (continued)\par\medskip
\includegraphics[width=0.88\linewidth,height=0.445\textheight,keepaspectratio]{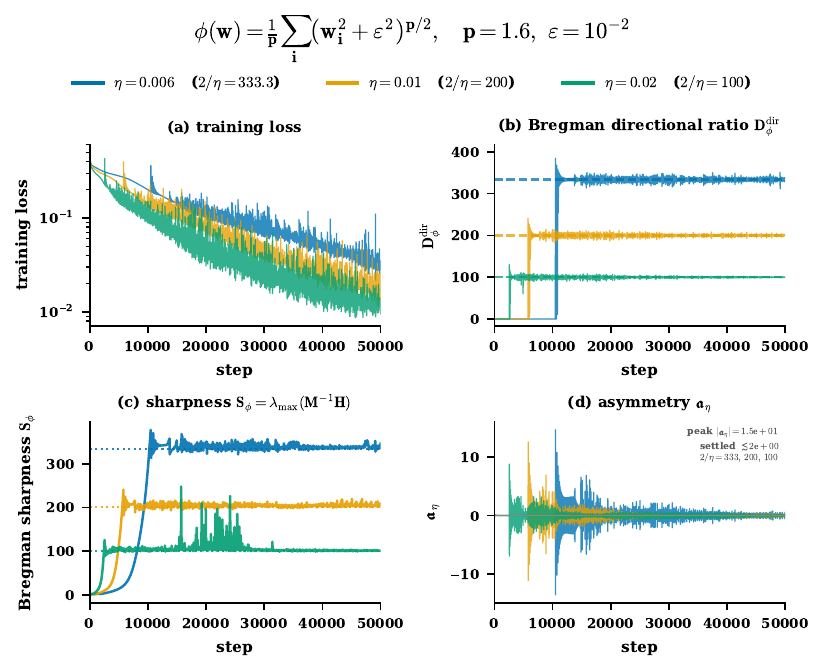}\par
\medskip
\includegraphics[width=0.88\linewidth,height=0.445\textheight,keepaspectratio]{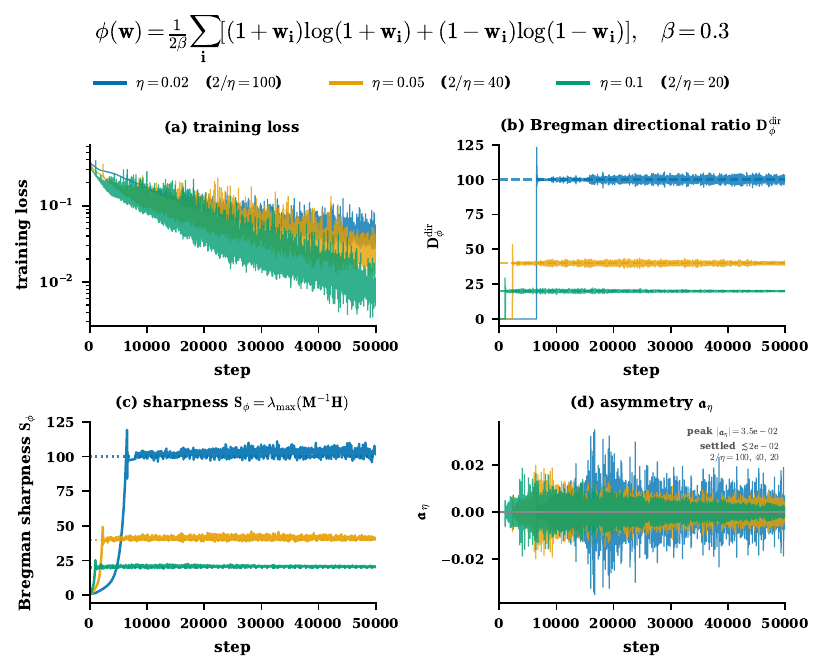}\par
\end{center}
\clearpage
\begin{center}
\textbf{ResNet, MSE Loss}\par\medskip
\includegraphics[width=0.88\linewidth,height=0.445\textheight,keepaspectratio]{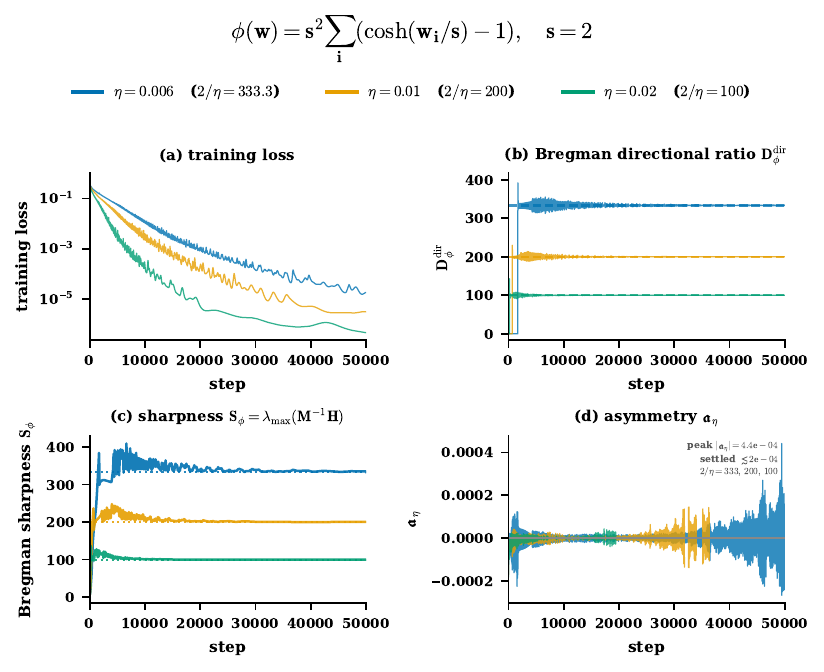}\par
\medskip
\includegraphics[width=0.88\linewidth,height=0.445\textheight,keepaspectratio]{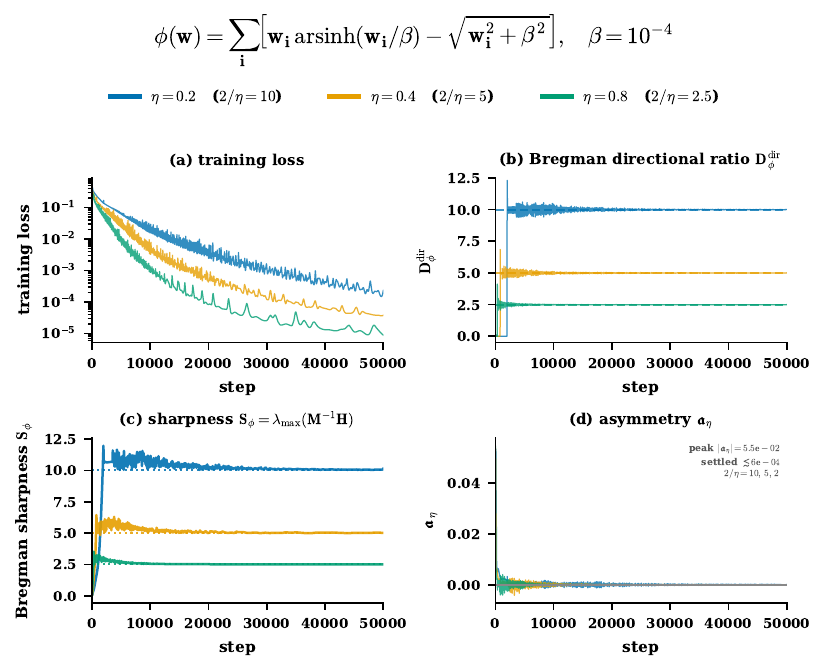}\par
\end{center}
\clearpage
\begin{center}
\textbf{ResNet, MSE Loss} (continued)\par\medskip
\includegraphics[width=0.88\linewidth,height=0.445\textheight,keepaspectratio]{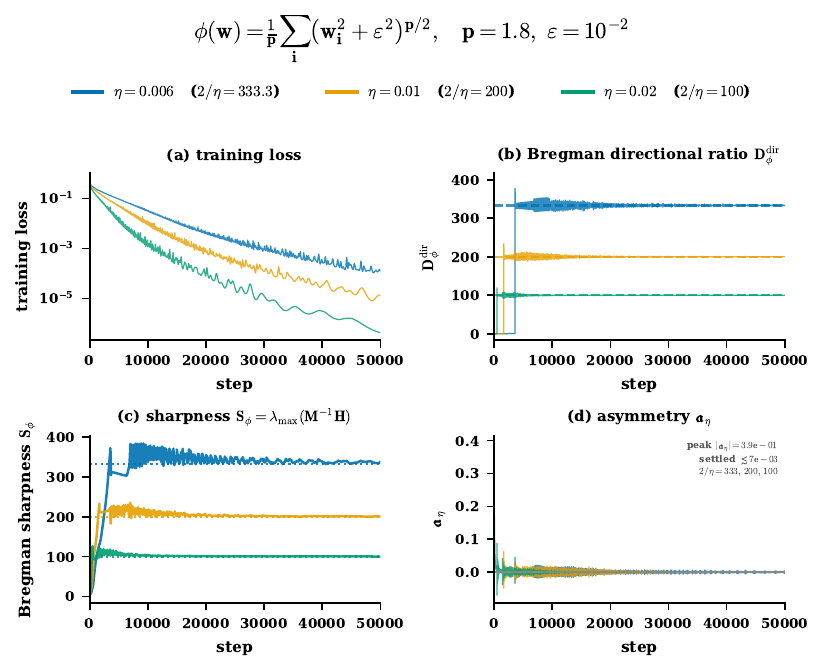}\par
\medskip
\includegraphics[width=0.88\linewidth,height=0.445\textheight,keepaspectratio]{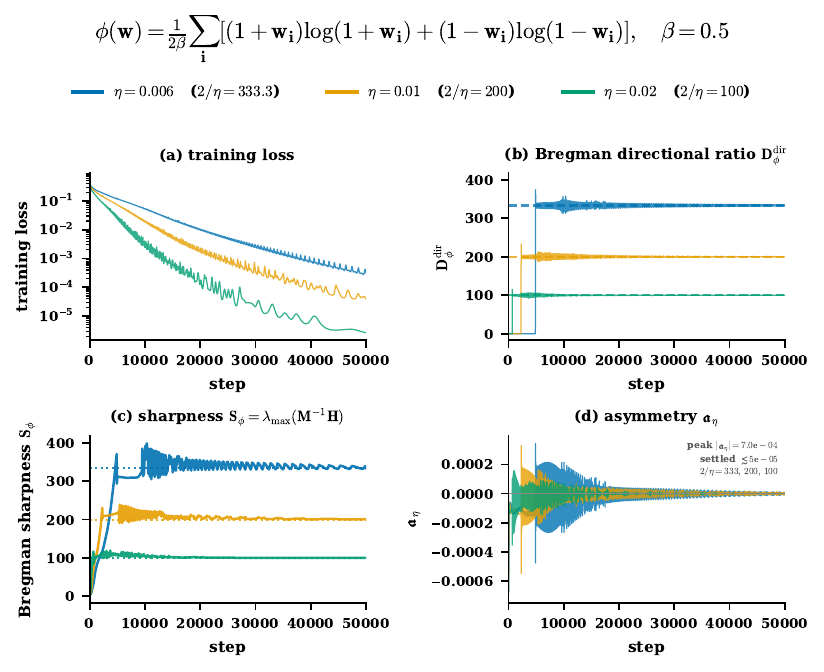}\par
\end{center}
\clearpage
\section{Sharpness for common mirror maps}
\label{app:sharpness_maps}

We give the expression of the sharpness introduced in Section~\ref{sec:sharpness} for several common mirror maps. For a separable mirror map
\[
\phi(w)=\sum_{i=1}^d \psi(w_i),
\]
we have
\[
M(w)=\nabla^2\phi(w)
=
\Diag\!\bigl(\psi''(w_i)\bigr).
\]
Hence the generalized sharpness takes the simple form
\[
S_\phi(w)
=
\lambda_{\max}\!\left(
\Diag\!\left(\frac{1}{\psi''(w_i)}\right)H(w)
\right),
\]
or, equivalently, using the symmetric representation,
\[
S_\phi(w)
=
\lambda_{\max}\!\left(
\Diag\!\left(\frac{1}{\sqrt{\psi''(w_i)}}\right)
H(w)
\Diag\!\left(\frac{1}{\sqrt{\psi''(w_i)}}\right)
\right).
\]

The resulting sharpness for the mirror geometries considered in this paper is
summarized below.
\[
\renewcommand{\arraystretch}{1.55}
\begin{array}{c|c|c}
\textbf{Mirror map} & \textbf{Mirror metric }M(w) & \textbf{Sharpness }S_\phi(w)
\\
\hline
\rule{0pt}{3ex}
\displaystyle
\phi(w)=\frac12\|w\|_2^2
&
I
&
\displaystyle
\lambda_{\max}(H)
\\[3mm]
\displaystyle
\phi(w)=\frac12 w^\top Pw
&
P
&
\displaystyle
\lambda_{\max}(P^{-1}H)
\\[3mm]
\displaystyle
\psi(u)=\frac{\mu}{2}u^2+\frac{\gamma}{4s^2}u^4
&
\displaystyle
\Diag\!\left(\mu+\frac{3\gamma}{s^2}w_i^2\right)
&
\displaystyle
\lambda_{\max}\!\left(
\Diag\!\left(
\frac{1}{\mu+3\gamma w_i^2/s^2}
\right)H
\right)
\\[4mm]
\displaystyle
\psi(u)=s^2(\cosh(u/s)-1)
&
\displaystyle
\Diag\!\left(\cosh(w_i/s)\right)
&
\displaystyle
\lambda_{\max}\!\left(
\Diag\!\left(\frac{1}{\cosh(w_i/s)}\right)H
\right)
\\[4mm]
\displaystyle
\psi_\beta(u)
=
u\,\operatorname{arsinh}(u/\beta)-\sqrt{u^2+\beta^2}
&
\displaystyle
\Diag\!\left(\frac{1}{\sqrt{w_i^2+\beta^2}}\right)
&
\displaystyle
\lambda_{\max}\!\left(
\Diag\!\left(\sqrt{w_i^2+\beta^2}\right)H
\right)
\\[4mm]
\displaystyle
\psi_\beta(u)
=
\frac{(1+u)\log(1+u)+(1-u)\log(1-u)}{2\beta}
&
\displaystyle
\Diag\!\left(\frac{1}{\beta(1-w_i^2)}\right)
&
\displaystyle
\lambda_{\max}\!\left(
\beta\,\Diag(1-w_i^2)H
\right)
\\[4mm]
\displaystyle
\psi_p(u)=\frac1p|u|^p
&
\displaystyle
(p-1)\Diag(|w_i|^{p-2})
&
\displaystyle
\frac{1}{p-1}
\lambda_{\max}\!\left(
\Diag(|w_i|^{2-p})H
\right)
\end{array}
\]

Thus the proposed definition recovers the usual Hessian sharpness
\(\lambda_{\max}(H)\) for gradient descent and the standard preconditioned
sharpness \(\lambda_{\max}(P^{-1}H)\) for a fixed preconditioner \(P\).
The remaining expressions are their direct state-dependent analogues for
nonquadratic mirror geometries.

\section{Recovering the covariance matrix}
\label{app:covariance}

The mirror central flow depends on the covariance \(\Sigma_t\) of the fast
edge of stability oscillations. This covariance is not a free parameter: its
support and amplitude are selected dynamically so that the active unstable
modes remain marginal. Importantly, we do not estimate the covariance on the iterates themselves, for example by making a moving covariance estimator. Instead, in this section, we derive a nonlinear
complementarity problem on $\Sigma_t$, explain why it is more involved than in the Euclidean
central flow, and give sufficient conditions under which the covariance is
well defined and can be recovered numerically.

Throughout this section, we fix an instant of the slow dynamics and suppress
the explicit dependence on \(t\). All quantities are evaluated at the current
center \(\bar w\). As elsewhere in the central flow construction, the
covariance is treated quasi-statically when determining the instantaneous
velocity.

\subsection{The covariance complementarity problem}

We first express the marginal stability conditions of Section~\ref{sec:covariance} in terms of the central flow velocity. Following the notation of \citet{cohen2025centralflows}, define
\begin{equation}
\label{eq:covariance_notation}
g(w):=\nabla\mathcal L(w),
\qquad
H(w):=\nabla^2\mathcal L(w),
\qquad
P(w):=\frac1\eta M(w)
      =\frac1\eta\nabla^2\phi(w),
\end{equation}
and introduce the upper stability gap
\begin{equation}
\label{eq:A_covariance}
A(w):=2P(w)-H(w)
=
\frac2\eta M(w)-H(w).
\end{equation}
The frozen region of upper stability corresponds to \(A(w)\succeq0\), and the
critical eigenspace at the Edge of Stability is
\begin{equation}
\label{eq:critical_space_covariance}
\mathcal U(w):=\ker A(w).
\end{equation}

At an active edge, persistent oscillations are supported only on marginal
generalized eigendirections. This is expressed by
\begin{equation}
\label{eq:static_covariance_complementarity}
0\preceq\Sigma
\ \perp\
A(\bar w)\succeq0,
\end{equation}
where \(X\perp Y\) denotes
\(\langle X,Y\rangle_F=0\). Since both matrices are positive semidefinite,
\eqref{eq:static_covariance_complementarity} is equivalent to
\[
\operatorname{Range}(\Sigma)
\subseteq
\ker A(\bar w)
=
\mathcal U(\bar w).
\]

The remaining question is the amplitude of the oscillations inside this
critical subspace. At regular times at which the active critical subspace does
not change discontinuously, marginal stability requires
\begin{equation}
\label{eq:dynamic_covariance_complementarity}
0\preceq\Sigma
\ \perp\
\dot A(\bar w)
\succeq_{\mathcal U(\bar w)}0.
\end{equation}
Here
\[
B\succeq_{\mathcal U}0
\]
means that the restriction of \(B\) to \(\mathcal U\) is positive semidefinite.

The EoS oscillations renormalize the preconditioning operator from \(P\) to
\begin{equation}
\label{eq:Pbar_covariance}
\overline P_\Sigma(w)
:=
P(w)
+
\frac{1}{2\eta}
\nabla^4\phi(w)[\Sigma].
\end{equation}
Equivalently,
\[
\overline P_\Sigma
=
\frac1\eta\overline M_\Sigma,
\qquad
\overline M_\Sigma
=
M+\frac12\nabla^4\phi[\Sigma].
\]

Using the mirror central flow equation, the instantaneous slow velocity is
\begin{equation}
\label{eq:covariance_velocity}
\dot{\bar w}
=
-\overline P_\Sigma^{-1}
\left[
g+\frac12\,DH^*[\Sigma]
\right],
\end{equation}
where \(DH^*\) denotes the adjoint differential of the Hessian map:
\[
DH(w)^*[\Sigma]
=
\nabla^3\mathcal L(w)[\Sigma].
\]

For a direction \(d\in\mathbb R^d\), let \(DA(w)[d]\) denote the directional
derivative of the matrix-valued stability gap. Define
\begin{align}
\alpha_\Sigma
&:=
-DA
\left[
\overline P_\Sigma^{-1}g
\right],
\label{eq:alpha_covariance}
\\
\beta_\Sigma[\Sigma']
&:=
-\frac12
DA
\left[
\overline P_\Sigma^{-1}
DH^*[\Sigma']
\right].
\label{eq:beta_covariance}
\end{align}
Substituting~\eqref{eq:covariance_velocity} into
\(\dot A=DA[\dot{\bar w}]\) gives
\begin{equation}
\label{eq:Adot_covariance}
\dot A
=
\alpha_\Sigma
+
\beta_\Sigma[\Sigma].
\end{equation}

Combining~\eqref{eq:dynamic_covariance_complementarity} and
\eqref{eq:Adot_covariance} yields the instantaneous covariance equation
\begin{equation}
\label{eq:mirror_covariance_dcp}
0\preceq\Sigma
\ \perp\
\alpha_\Sigma+\beta_\Sigma[\Sigma]
\succeq_{\mathcal U}0.
\end{equation}

The Euclidean central flow leads to a particularly simple complementarity
problem because the oscillation response is generated by a symmetric positive
semidefinite Gram operator. Mirror descent loses this structure in general.

To make this explicit, define the bilinear form
\begin{equation}
\label{eq:beta_bilinear}
\beta_\Sigma[\Sigma',\Sigma'']
:=
\left\langle
\Sigma',
\beta_\Sigma[\Sigma'']
\right\rangle_F.
\end{equation}
Since
\[
A=2P-H,
\]
the adjoint differential satisfies
\[
DA^*[\Sigma']
=
2DP^*[\Sigma']
-
DH^*[\Sigma'].
\]
Hence
\begin{align}
\beta_\Sigma[\Sigma',\Sigma'']
&=
\frac12
\left\langle
DH^*[\Sigma'],
DH^*[\Sigma'']
\right\rangle_{\overline P_\Sigma^{-1}}
\nonumber
-
\left\langle
DP^*[\Sigma'],
DH^*[\Sigma'']
\right\rangle_{\overline P_\Sigma^{-1}},
\label{eq:beta_split}
\end{align}
where $\langle a,b\rangle_{\overline P_\Sigma^{-1}}:=a^\top\overline P_\Sigma^{-1}b$.

For gradient descent,
\[
P=\eta^{-1}I,
\qquad
DP=0,
\qquad
\overline P_\Sigma=P,
\]
so
\begin{equation}
\label{eq:beta_gd}
\beta_{\mathrm{GD}}[\Sigma',\Sigma'']
=
\frac{\eta}{2}
\left\langle
DH^*[\Sigma'],
DH^*[\Sigma'']
\right\rangle.
\end{equation}
This is a symmetric positive semidefinite Gram form. If this Gram operator is positive definite on the symmetric matrices supported on the critical subspace, then $F$ (defined below) is strongly monotone.

For mirror descent, $DP\neq0$. It reflects the fact that moving the parameters changes not only the
loss curvature but also the preconditioning geometry itself. In general,
\[
\beta_\Sigma[\Sigma',\Sigma'']
\neq
\beta_\Sigma[\Sigma'',\Sigma'],
\]
and therefore the covariance response need not be generated by a symmetric
positive semidefinite operator.

There is a second difficulty: both \(\alpha_\Sigma\) and
\(\beta_\Sigma\) depend on \(\Sigma\) through the renormalized preconditioner
\(\overline P_\Sigma^{-1}\). Consequently, unlike in gradient descent, the
mirror covariance closure is generally a \emph{nonlinear} semidefinite
complementarity problem.

Let \(k=\dim\mathcal U(\bar w)\), and let
\[
U\in\mathbb R^{d\times k},
\qquad
U^\top U=I_k,
\]
have columns spanning \(\mathcal U(\bar w)\). Because the covariance is
supported on the critical subspace, it can be written uniquely as
\begin{equation}
\label{eq:Sigma_UXU}
\Sigma
=
UXU^\top,
\qquad
X\in\mathbb S_+^k.
\end{equation}

Define
\begin{equation}
\label{eq:F_covariance}
F(X)
:=
U^\top
\left(
\alpha_{UXU^\top}
+
\beta_{UXU^\top}[UXU^\top]
\right)
U.
\end{equation}
By construction,
\[
F(X)
=
U^\top\dot A\,U
\]
is the first-order motion of the stability gap restricted to the
currently critical modes. The covariance closure~\eqref{eq:mirror_covariance_dcp} therefore reduces to
the nonlinear complementarity problem
\begin{equation}
\label{eq:X_covariance_ncp}
0\preceq X^\star
\ \perp\
F(X^\star)\succeq0.
\end{equation}
Equivalently,
\[
X^\star\succeq0,
\qquad
F(X^\star)\succeq0,
\qquad
\langle X^\star,F(X^\star)\rangle_F=0.
\]

\subsection{A projected solver for the covariance}

Having reduced the problem to the critical subspace, we can work directly with $X$ rather than the full covariance matrix. To recover $\Sigma$, we use the following algorithm
\begin{equation}
\label{eq:covariance_solver}
X^{(r+1)}
=
\Pi_{\mathbb S_+^k}
\left(
X^{(r)}
-cF(X^{(r)})
\right),
\end{equation}
where \(\Pi_{\mathbb S_+^k}\) denotes Euclidean projection onto the positive
semidefinite cone. Numerically, this projection is obtained by an
eigendecomposition followed by truncation of the negative eigenvalues.

A solution of the complementarity problem is a fixed point of this iteration
for every $c>0$, and conversely. Under the following assumptions, the iteration converges geometrically.

\begin{proposition}[Convergence of the projected covariance solver]
\label{prop:covariance_convergence}
Suppose that~\eqref{eq:X_covariance_ncp} admits a solution $X^\star$.
Let $\mathcal D=\mathbb S_+^k\cap\{X:\|X-X^\star\|_F\le R\}$ for some
$R>0$, and assume that $\overline M_{UXU^\top}(\bar w)\succ0$ on
$\mathcal D$. Suppose that $F$ is $\mu$-strongly monotone and $L_F$-Lipschitz
on $\mathcal D$, i.e., for all $X,Y\in\mathcal D$,
\begin{align*}
\langle F(X)-F(Y),X-Y\rangle_F&\ge\mu\|X-Y\|_F^2,\\
\|F(X)-F(Y)\|_F&\le L_F\|X-Y\|_F,
\end{align*}
where $0<\mu\le L_F$. Then the solution is unique in $\mathcal D$, and for
$X^{(0)}\in\mathcal D$ and $0<c<2\mu/L_F^2$, the iterates remain in
$\mathcal D$ and converge linearly to $X^\star$:
\begin{equation}
\label{eq:covariance_convergence_rate}
\|X^{(r)}-X^\star\|_F
\le (1-2c\mu+c^2L_F^2)^{r/2}\|X^{(0)}-X^\star\|_F,
\qquad r\ge1.
\end{equation}
If, instead of the local assumptions, $\overline M_{UXU^\top}(\bar w)\succ0$
for all $X\in\mathbb S_+^k$ and $F$ is $\mu$-strongly monotone and
$L_F$-Lipschitz on the entire positive semidefinite cone, then a solution
exists and is globally unique, without assuming existence beforehand.
For $0<c<2\mu/L_F^2$, the convergence bound~\eqref{eq:covariance_convergence_rate}
holds from any initialization in $\mathbb S_+^k$.
\end{proposition}

The proof is given in Appendix~\ref{app:proofs}. These conditions are not guaranteed for arbitrary mirror maps.

\section{The Bregman asymmetry correction}
\label{app:asymmetry}

In Section~\ref{sec:eos}, we observed that the asymmetry correction is small relative to $2/\eta$ in our experiments. We now study how this correction depends on the variation of the mirror metric along a step. The identity in Theorem~\ref{thm:one_step} differs from its counterparts for symmetric displacement costs through the correction
\[
\asym_{\eta}(\phi;w,y)
=
\frac{1}{\eta}
\left(
\frac{D_\phi(w,y)}{D_\phi(y,w)}-1
\right).
\]
This term is entirely geometric: it does not involve the loss, but measures
the discrepancy between the forward and reverse costs of the same displacement
under the Bregman geometry.

Let \(u=y-w\), and assume that the segment \([w,y]\) is contained in
\(\Omega\). The two orientations of the Bregman divergence can be written as
\begin{align}
D_\phi(y,w)
&=
\int_0^1
(1-s)\,
u^\top M(w+s u)u\,ds,
\label{eq:breg_forward_integral}
\\
D_\phi(w,y)
&=
\int_0^1
s\,
u^\top M(w+s u)u\,ds.
\label{eq:breg_reverse_integral}
\end{align}
Thus, both quantities integrate the same local metric along the same segment,
but assign opposite weights to its two ends. If the metric is constant along
the step, the two quantities coincide; asymmetry appears only because the
mirror geometry varies as the parameters move.

The following proposition expresses the correction in terms of the third derivative of the mirror map.

\begin{proposition}[Integral representation of the asymmetry correction]
\label{prop:asym_exact}
For every \(w\neq y\) such that \([w,y]\subset\Omega\),
\begin{equation}
\label{eq:asym_exact_integral}
\asym_{\eta}(\phi;w,y)
=
\frac{1}{
\eta D_\phi(y,w)
}
\int_0^1
s(1-s)\,
\nabla^3\phi(w+s u)[u,u,u]\,ds,
\qquad
u=y-w.
\end{equation}
\end{proposition}

Hence, while the leading Bregman cost is determined by the metric
\(M=\nabla^2\phi\), its directional asymmetry is generated by the variation
of this metric, through \(\nabla^3\phi\). The sign of the correction is not
fixed: depending on whether the geometry becomes stiffer or softer along the
update direction, the descent threshold for a finite step may lie slightly
above or below \(2/\eta\).

For a small displacement \(u\), both orientations of the Bregman divergence
have the same quadratic term,
\[
D_\phi(w+u,w)
=
\frac12 u^\top M(w)u+O(\|u\|^3),
\qquad
D_\phi(w,w+u)
=
\frac12 u^\top M(w)u+O(\|u\|^3).
\]
Their difference therefore first appears at cubic order.

More precisely:

\begin{proposition}[Local expansion]
\label{prop:asym_local}
Suppose that \(\phi\in C^4\) and \(M(w)\succ0\). As \(u\to0\),
\begin{equation}
\label{eq:asym_local}
\asym_\eta(\phi;w,w+u)
=
\frac{1}{3\eta}
\frac{
\nabla^3\phi(w)[u,u,u]
}{
u^\top M(w)u
}
+
O\!\left(\frac{\|u\|^2}{\eta}\right).
\end{equation}
Equivalently, relative to the leading EoS scale,
\begin{equation}
\label{eq:asym_relative_local}
\frac{
\asym_\eta(\phi;w,w+u)
}{
2/\eta
}
=
\frac16
\frac{
\nabla^3\phi(w)[u,u,u]
}{
u^\top M(w)u
}
+
O(\|u\|^2).
\end{equation}
\end{proposition}

Thus, the Bregman displacement cost is quadratic in the step, whereas its
asymmetry is an effect of third order in the displacement. Relative to \(2/\eta\), the
correction is therefore first order in the amount by which the mirror metric
changes over one update.

The absence of such a correction for quadratic geometries (gradient descent, preconditioned gradient descent...) is not accidental.

\begin{corollary}[Symmetric Bregman geometries]
\label{cor:asym_quadratic}
Assume that \(\Omega\) is connected and that \(\phi\in C^4(\Omega)\) with \(M\succ0\). Then
\[
\asym_\eta(\phi;w,y)=0
\qquad
\text{for all }w\neq y
\]
if and only if
\[
\nabla^3\phi\equiv0.
\]
Equivalently, up to an affine term,
\[
\phi(w)=\frac12 w^\top P w
\]
for some constant \(P\succ0\).
\end{corollary}

Therefore, \(\asym_\eta\) measures the departure from quadratic mirror geometry over a finite step.

The previous expansion is local. A bound for finite steps follows under mild
regularity of the mirror metric. Assume along \([w,y]\) that
\begin{equation}
\label{eq:metric_regular_assumptions}
M(z)\succeq\mu_\phi I,
\qquad
\|M(x)-M(y)\|_{\mathrm{op}}
\le
L_\phi\|x-y\|,
\end{equation}
and define
\[
\kappa_\phi:=\frac{L_\phi}{\mu_\phi}.
\]
The quantity \(\kappa_\phi\) measures the rate of variation of the mirror
metric relative to its local scale.

\begin{proposition}[Relative asymmetry bound]
\label{prop:asym_bound}
Under~\eqref{eq:metric_regular_assumptions},
\begin{equation}
\label{eq:asym_bound}
\left|
\frac{
\asym_\eta(\phi;w,y)
}{
2/\eta
}
\right|
\le
\frac{\kappa_\phi}{6}\|y-w\|.
\end{equation}
In particular,
\begin{equation}
\label{eq:corrected_threshold_bound}
\frac{2}{\eta}
+\asym_\eta(\phi;w,y)
=
\frac{2}{\eta}
\left(
1+O\!\left(\kappa_\phi\|y-w\|\right)
\right).
\end{equation}
\end{proposition}

This explains the small magnitude observed in our experiments. Whenever the
mirror metric varies only moderately over a single optimization step,
\[
\kappa_\phi\|w_{t+1}-w_t\|\ll1,
\]
the descent boundary for a finite step remains close to the frozen stability
scale \(2/\eta\).

Importantly, this does not imply that Bregman asymmetry is universally
negligible. The correction may become significant when the metric changes
rapidly over one update, for instance close to strongly curved regions of a
mirror geometry or near the boundary of its domain. An interesting follow up to this work consists in considering mirror maps with an extra temporal dependency $\phi(w_t, \nu_t)$. Such questions have been considered for example in \cite{cohen2025centralflows}. For such mirror maps, it is possible to make $\asym_\eta$ arbitrarly large at each $t$. Thus, we only claim that $\asym_\eta$ is small in the deep learning experiments reported here.

\section{A projected interpretation of the mirror central flow}
\label{app:projection}

The projection formulation of the gradient descent central flow provides a
particularly geometric interpretation of the Edge of Stability:
among all instantaneous velocities that remain compatible with the stable
region, the central flow selects the one closest to the unconstrained
gradient flow direction \citep{cohen2025centralflows}. We now derive the
corresponding interpretation for mirror descent.

The mirror setting differs in two important respects. First, the upper
stability boundary is determined jointly by the loss curvature and the mirror
metric. Second, the EoS oscillations renormalize the metric itself. As a
result, both the vector being projected and the metric in which the projection
is performed depend self-consistently on the oscillation covariance.

Throughout this section, all derivatives with respect to \(w\) are understood
with the instantaneous covariance \(\Sigma\) frozen. The statements below are
to be interpreted within the quasi-static central flow approximation
of Section~\ref{sec:central_flow}.

Recall the upper stability gap $A_\eta(w):=2M(w)/\eta-H(w)$ and the critical eigenspace $\mathcal U(w):=\ker A_\eta(w)$ from Appendix~\ref{app:covariance}. We define the corresponding \emph{frozen upper stability region} by
\begin{equation}
\label{eq:upper_stability_region}
\mathcal S_{\phi,\eta}
:=
\left\{
w:\,
A_\eta(w)\succeq0
\right\}
=
\left\{
w:\,
S_\phi(w)\le\frac{2}{\eta}
\right\}.
\end{equation}

For a symmetric matrix \(B\), we write
\[
B\succeq_{\mathcal U}0
\qquad\Longleftrightarrow\qquad
u^\top Bu\ge0
\quad
\text{for every }u\in\mathcal U.
\]
The first-order cone of velocities that do not leave the upper stability
region through an active critical mode is then
\begin{equation}
\label{eq:linearized_stability_cone}
\mathcal K_w
:=
\left\{
d\in\mathbb R^d:
DA_\eta(w)[d]
\succeq_{\mathcal U(w)}0
\right\}.
\end{equation}

Thus, \(d\in\mathcal K_w\) precisely when every currently marginal
generalized eigenvalue moves toward the stable side, or remains marginal, to
first order.

For a frozen covariance \(\Sigma\succeq0\), recall the mirror metric at the EoS
\begin{equation}
\label{eq:projection_Mbar}
\overline M_\Sigma(w)
:=
M(w)
+
\frac12\nabla^4\phi(w)[\Sigma].
\end{equation}
We assume throughout this section that
\[
\overline M_\Sigma(w)\succ0.
\]

Define also the covariance-dependent base objective
\begin{equation}
\label{eq:projection_base_objective}
\mathcal J_\Sigma(w)
:=
\mathcal L(w)
+
\frac1\eta
\left\langle M(w),\Sigma\right\rangle_F .
\end{equation}
The corresponding unconstrained velocity is
\begin{equation}
\label{eq:projection_base_velocity}
v_\Sigma(w)
:=
-\eta
\overline M_\Sigma(w)^{-1}
\nabla\mathcal J_\Sigma(w).
\end{equation}

\begin{proposition}[Projection onto the linearized upper stability cone]
\label{prop:mirror_projection_linearized}
Suppose that
\(\overline M_\Sigma(\bar w)\succ0\) and that
\(\Sigma\) satisfies~\eqref{eq:static_covariance_complementarity} and~\eqref{eq:dynamic_covariance_complementarity}. Then the mirror
central flow velocity is the unique solution of
\begin{equation}
\label{eq:mirror_projection_problem}
\dot{\bar w}
=
\operatorname*{argmin}_{d\in\mathcal K_{\bar w}}
\frac12
\left\|
d-v_\Sigma(\bar w)
\right\|_{\overline M_\Sigma}^{2}.
\end{equation}
Equivalently,
\begin{equation}
\label{eq:mirror_projection_linearized}
\dot{\bar w}
=
\Pi_{\mathcal K_{\bar w}}^{\overline M_\Sigma}
\left[
-\eta\overline M_\Sigma^{-1}
\nabla\mathcal J_\Sigma(\bar w)
\right].
\end{equation}
Moreover, the dual multiplier associated with the active semidefinite
stability constraint is
\begin{equation}
\label{eq:covariance_multiplier}
\Lambda
=
\frac{\eta}{2}\Sigma.
\end{equation}
\end{proposition}
The proof is given in Appendix~\ref{app:proofs}.

This gives a direct interpretation of the oscillation covariance:
\[
\text{oscillation covariance}
\quad\longleftrightarrow\quad
\text{Lagrange multiplier of the EoS stability constraint}.
\]
Persistent oscillations are therefore not merely fluctuations around the slow
trajectory. Their covariance determines the reaction force required
to keep that trajectory on the stable side of the EoS boundary.

The projection is performed in the metric
\(\overline M_\Sigma\), so the word ``closest'' in
Proposition~\ref{prop:mirror_projection_linearized} has a geometric meaning:
among all first-order stable velocities, the central flow selects the one
requiring the smallest correction to \(v_\Sigma\) as measured by the
mirror geometry after renormalization.

Proposition~\ref{prop:mirror_projection_linearized} does not require us to
identify the linearized cone \(\mathcal K_w\) with the actual tangent cone of
\(\mathcal S_{\phi,\eta}\). Under a standard constraint qualification, the
two coincide.

\begin{corollary}[Formulation using the tangent cone]
\label{cor:mirror_projection_tangent}
Suppose that a standard Robinson-type constraint qualification holds at
\(w\in\partial\mathcal S_{\phi,\eta}\). A sufficient local condition is the
existence of a direction \(h\in\mathbb R^d\) such that
\begin{equation}
\label{eq:projection_CQ}
DA_\eta(w)[h]\succ_{\mathcal U(w)}0.
\end{equation}
Then
\[
\mathcal K_w
=
T_w\mathcal S_{\phi,\eta},
\]
and hence
\begin{equation}
\label{eq:mirror_projection_tangent}
\dot{\bar w}
=
\Pi_{T_{\bar w}\mathcal S_{\phi,\eta}}^{\overline M_\Sigma}
\left[
-\eta\overline M_\Sigma^{-1}
\nabla\mathcal J_\Sigma(\bar w)
\right].
\end{equation}
\end{corollary}

The proof is given in Appendix~\ref{app:proofs}.

Thus, whenever the active semidefinite boundary is regular, the mirror central
flow is a projected flow on the frozen upper stability region.

This formulation is local: the set
\(\mathcal S_{\phi,\eta}\) need not be globally convex. The projection is onto
its tangent cone at the current point and is therefore an instantaneous
characterization of the central flow velocity.
\begin{figure}[!htbp]
\centering
\begin{tikzpicture}[>=Latex, font=\small,
  stable/.style={fill=teal!8},
  drift/.style={-{Latex[length=3mm]},very thick,blue!70!black},
  projected/.style={-{Latex[length=3mm]},very thick,teal!65!black},
  reaction/.style={-{Latex[length=3mm]},thick,orange!85!black},
  block/.style={draw=black!35,rounded corners=3pt,fill=black!2,
    align=center,inner sep=6pt,text width=4.15cm}]
\begin{scope}[x=1.05cm,y=1.05cm]
  \fill[teal!8] (-.85,-1.00) rectangle (4.05,0);
  \fill[red!5] (-.85,0) rectangle (4.05,3.12);
  \draw[black!65,thick] (-.85,0)--(4.05,0);
  \node[anchor=west,font=\footnotesize\bfseries] at (-.85,3.43)
    {(a) Instantaneous velocity space};
  \node[anchor=west,teal!65!black,font=\footnotesize] at (-.72,-.75)
    {Admissible cone $\mathcal K_{\bar w}$};
  \node[anchor=west,red!55!black,font=\footnotesize] at (-.72,2.94)
    {Sharpening directions};
  \node[anchor=west,font=\footnotesize] at (2.1,-.17)
    {$\partial\mathcal K_{\bar w}$};
  \coordinate (O) at (0,0);
  \coordinate (V) at (2,1.5);
  \coordinate (D) at (1.1,0);
  \draw[blue!45,densely dashed,thick,rotate around={45:(V)}]
    (V) ellipse [x radius=1.89737,y radius=.94868];
  \draw[blue!30,densely dashed,rotate around={45:(V)}]
    (V) ellipse [x radius=.95,y radius=.475];
  \draw[drift] (O)--(V) node[pos=.65,above left] {$v_\Sigma$};
  \draw[projected] (O)--(D) node[midway,below=3pt] {$\dot{\bar w}$};
  \draw[reaction] (V)--(D) node[pos=.56,right=2pt,font=\scriptsize] {reaction};
  \fill[black] (O) circle (1.6pt) node[below left] {$0$};
  \fill[blue!70!black] (V) circle (1.6pt);
  \fill[teal!65!black] (D) circle (1.6pt);
  \node[blue!65!black,align=center,font=\scriptsize,anchor=west]
      at (-.73,1.92) {Metric-distance\\contours};
  \draw[blue!45,thin] (.6,1.87)--(1.02,1.65);
\end{scope}
\begin{scope}[shift={(5.15cm,0cm)}]
  \node[anchor=west,font=\footnotesize\bfseries] at (0,3.60cm)
    {(b) Self-consistent geometry};
  \node[block,fill=orange!8] (cov) at (2.3,2.91) {Oscillation covariance $\Sigma$};
  \node[block,fill=blue!5,below=5mm of cov] (geom)
    {$\overline M_\Sigma=M+\frac12\nabla^4\phi[\Sigma]$\\[2pt]
    $v_\Sigma=-\eta\overline M_\Sigma^{-1}\nabla\mathcal J_\Sigma$};
  \node[block,fill=teal!7,below=5mm of geom] (proj)
    {$\dot{\bar w}=\Pi_{\mathcal K_{\bar w}}^{\overline M_\Sigma}(v_\Sigma)$};
  \node[block,below=5mm of proj] (close)
    {Marginal-stability complementarity};
  \draw[-{Latex},black!65] (cov)--(geom);
  \draw[-{Latex},black!65] (geom)--(proj);
  \draw[-{Latex},black!65] (proj)--(close);
  \draw[-{Latex},orange!85!black,thick,rounded corners=5pt]
    (close.east)--++(.35,0)|-(cov.east);
\end{scope}
\end{tikzpicture}
\caption{Schematic projected interpretation of the mirror central flow.
\textbf{(a)} For a single regular active mode, admissible velocities form a
halfspace. The unconstrained drift $v_\Sigma$ points toward increasing sharpness;
its closest admissible velocity $\dot{\bar w}$ is determined in the
renormalized metric $\overline M_\Sigma$, illustrated by the elliptical
metric-distance contours centered at $v_\Sigma$. The reaction is metric-normal
to the boundary, and need not be Euclidean-normal.
\textbf{(b)} The same covariance determines the drift and metric and is selected
by the marginal-stability closure. This is an instantaneous schematic, not an
assertion of global convexity of the stability region.}
\label{fig:projected_mirror_flow}
\end{figure}
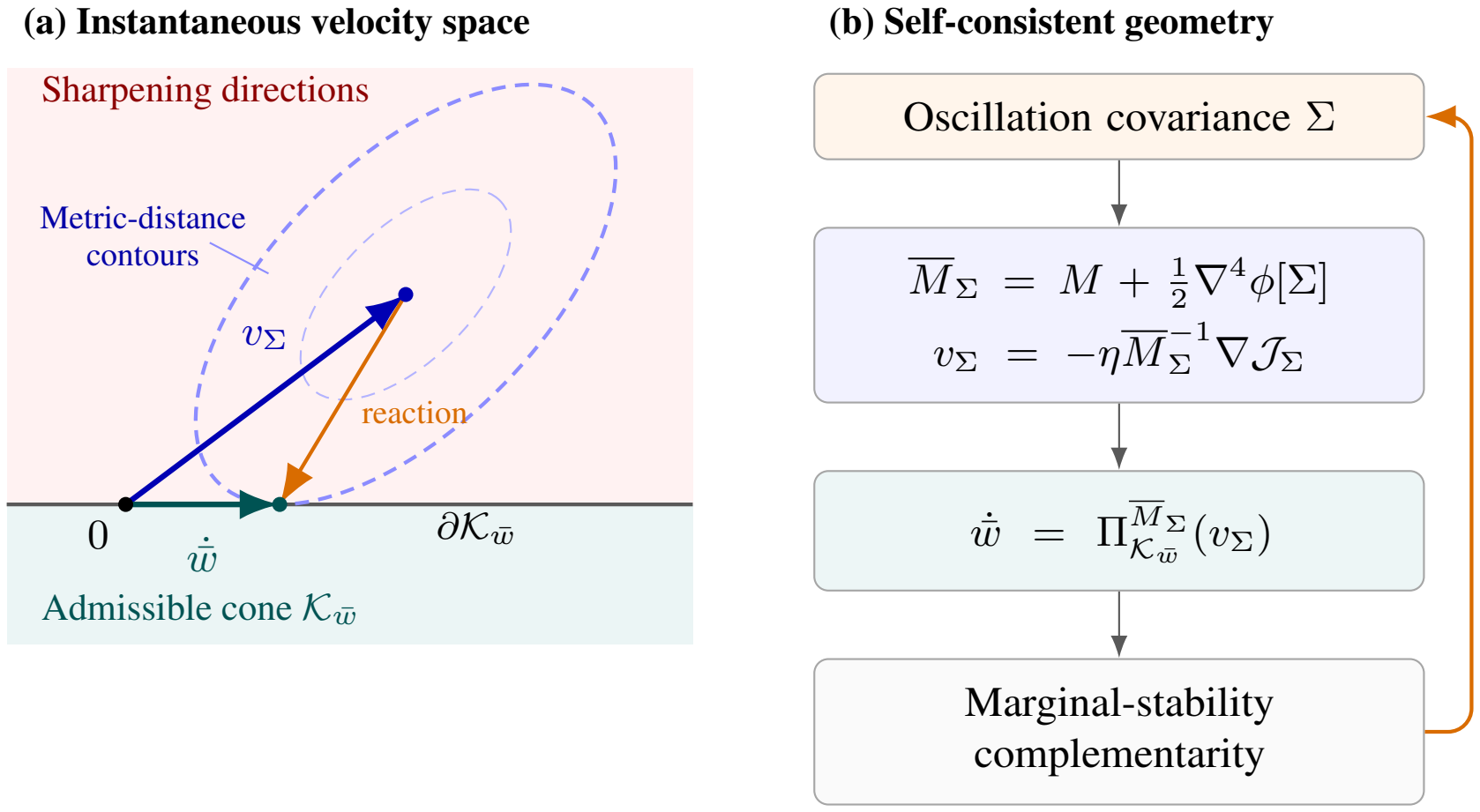
\section{Proofs}
\label{app:proofs}

We collect here the proofs of the results in the paper and the details of the central flow derivation. We first consider the loss variation and Bregman asymmetry, before turning to the averaged dynamics and the covariance closure.

\subsection{Identities for finite steps}

\begin{proof}[Proof of Theorem~\ref{thm:one_step}]
Write $w=w_t$, $y=w_{t+1}$ and $u=y-w$. The definition of the Bregman
 divergence gives
\begin{equation*}
 D_\phi(y,w)+D_\phi(w,y)
 =\langle\nabla\phi(y)-\nabla\phi(w),u\rangle.
\end{equation*}
Taking the inner product of the dual update~\eqref{eq:md_dual} with $u$ yields
\[
\langle\nabla\mathcal L(w),u\rangle
=-\eta^{-1}\bigl(D_\phi(y,w)+D_\phi(w,y)\bigr).
\]
On the other hand, $D_{\mathcal L}(y,w)=\mathcal L(y)-\mathcal L(w)
-\langle\nabla\mathcal L(w),u\rangle$. Substitution and factorization give
\begin{align*}
\mathcal L(y)-\mathcal L(w)
&=D_{\mathcal L}(y,w)-\frac{D_\phi(y,w)+D_\phi(w,y)}{\eta}\\
&=D_\phi(y,w)\left[
D_\phi^{\mathrm{dir}}(w,y)-\frac{1}{\eta}
\left(1+\frac{D_\phi(w,y)}{D_\phi(y,w)}\right)\right]\\
&=D_\phi(y,w)\left[D_\phi^{\mathrm{dir}}(w,y)
-\left(\frac{2}{\eta}+\asym_\eta(\phi;w,y)\right)\right].
\end{align*}
Since $D_\phi(y,w)>0$ for $y\ne w$, the sign of the bracket is the sign of the
loss variation. This proves both~\eqref{eq:one_step} and~\eqref{eq:exact_descent}.
\end{proof}

\begin{proof}[Proof of Proposition~\ref{prop:pathwise}]
Let $u=y-w\ne0$ and $z_s=w+su$. Taylor's theorem with integral remainder gives,
for any twice continuously differentiable $G$,
\[
D_G(y,w)=\int_0^1(1-s)u^\top\nabla^2 G(z_s)u\,ds.
\]
Since $M(z_s)\succ0$, the generalized Rayleigh quotient implies
\[
u^\top H(z_s)u\le S_\phi(z_s)u^\top M(z_s)u.
\]
Multiplying by $1-s\ge0$ and integrating gives
\begin{align*}
D_{\mathcal L}(y,w)
&\le\int_0^1(1-s)S_\phi(z_s)u^\top M(z_s)u\,ds\\
&\le \left(\sup_{z\in[w,y]}S_\phi(z)\right)D_\phi(y,w).
\end{align*}
The denominator is strictly positive, so division establishes the result.
\end{proof}

\begin{proof}[Proof of Proposition~\ref{prop:asym_exact}]
Write $h(s)=u^\top M(w+su)u$. Taylor's integral formula, applied in both
orientations (with a change of variable in the reverse orientation), gives
$D_\phi(y,w)=\int_0^1(1-s)h(s)\,ds$ and
$D_\phi(w,y)=\int_0^1s h(s)\,ds$. Consequently,
\begin{align*}
D_\phi(w,y)-D_\phi(y,w)
&=\int_0^1(2s-1)h(s)\,ds\\
&=-[s(1-s)h(s)]_0^1+\int_0^1s(1-s)h'(s)\,ds\\
&=\int_0^1s(1-s)\nabla^3\phi(w+su)[u,u,u]\,ds.
\end{align*}
Dividing by $\eta D_\phi(y,w)$ proves~\eqref{eq:asym_exact_integral}.
\end{proof}

\begin{proof}[Proof of Proposition~\ref{prop:asym_local}]
Set $q=u^\top M(w)u$ and $b=\nabla^3\phi(w)[u,u,u]$. Since $\phi\in C^4$,
$h(s)=q+sb+O(\|u\|^4)$ uniformly in $s\in[0,1]$. Integration yields
\begin{align*}
D_\phi(w+u,w)&=\tfrac12q+\tfrac16b+O(\|u\|^4),\\
D_\phi(w,w+u)&=\tfrac12q+\tfrac13b+O(\|u\|^4).
\end{align*}
The positive definiteness of $M(w)$ implies $q\ge\lambda_{\min}(M(w))\|u\|^2$,
so $b/q=O(\|u\|)$. Thus
\begin{align*}
\frac{D_\phi(w,w+u)}{D_\phi(w+u,w)}-1
&=\frac{b/6+O(\|u\|^4)}{q/2+b/6+O(\|u\|^4)}\\
&=\frac{b}{3q}+O(\|u\|^2).
\end{align*}
Multiplication by $1/\eta$ gives~\eqref{eq:asym_local}; normalization by
$2/\eta$ gives~\eqref{eq:asym_relative_local}.
\end{proof}

\begin{proof}[Proof of Corollary~\ref{cor:asym_quadratic}]
If the correction vanishes identically, take $u=\epsilon v$ for any $v\ne0$ and
$\epsilon>0$ sufficiently small. Proposition~\ref{prop:asym_local} implies
\[
0=\frac{\epsilon}{3\eta}
\frac{\nabla^3\phi(w)[v,v,v]}{v^\top M(w)v}+O(\epsilon^2/\eta).
\]
Dividing by $\epsilon$ and passing to the limit shows that
$\nabla^3\phi(w)[v,v,v]=0$ for every $v$. By polarization, the symmetric
trilinear form $\nabla^3\phi(w)$ vanishes. As $w$ is arbitrary and $\Omega$ is
connected, the Hessian is a constant positive definite matrix $P$; integrating
shows $\phi(w)=\frac12 w^\top Pw+a^\top w+b_0$ for a constant vector $a$ and
scalar $b_0$. Conversely, affine terms cancel from the divergence, and for
such a quadratic map $D_\phi(y,w)=\tfrac12(y-w)^\top P(y-w)$ is symmetric.
\end{proof}

\begin{proof}[Proof of Proposition~\ref{prop:asym_bound}]
The metric Lipschitz assumption implies $|h'(s)|\le L_\phi\|u\|^3$. Hence
\[
\left|\int_0^1s(1-s)h'(s)\,ds\right|
\le\frac{L_\phi}{6}\|u\|^3,
\qquad
D_\phi(y,w)\ge\frac{\mu_\phi}{2}\|u\|^2.
\]
By Proposition~\ref{prop:asym_exact},
$|\asym_\eta|\le L_\phi\|u\|/(3\eta\mu_\phi)$. Dividing by $2/\eta$ gives
~\eqref{eq:asym_bound}, from which~\eqref{eq:corrected_threshold_bound} follows.
\end{proof}

\subsection{Central flow derivations and proofs}

We now turn from the discrete updates to the local average of the iterates. After detailing the averaging calculation, we prove the results on the covariance solver and the projected interpretation.

\paragraph{Derivation of the averaged equation.}
For a smooth $G$, Taylor expansion of $\nabla G(\bar w+\delta)$ around $\bar w$
gives the constant term, the linear term $\nabla^2G(\bar w)\delta$ and the
quadratic term $\frac12\nabla^3G(\bar w)[\delta,\delta]$. Averaging with
$\mathbb E[\delta]=0$ and $\mathbb E[\delta\delta^\top]=\Sigma$ yields the
second-order expression in Section~\ref{sec:central_flow}. For example, if
$G\in C^3$ and the oscillations are uniformly small in a compact neighborhood,
the averaged remainder is $o(\mathbb E\|\delta\|^2)$ as their maximal amplitude
vanishes. Averaging the dual update over a sliding window of fixed length
commutes with the discrete difference. Replacing that difference by a slow-time
derivative and differentiating the retained Taylor polynomial gives
\begin{align*}
\frac{d}{dt}\left(\nabla\phi(\bar w_t)
+\tfrac12\nabla^3\phi(\bar w_t)[\Sigma_t]\right)
&=\left(M(\bar w_t)+\tfrac12\nabla^4\phi(\bar w_t)[\Sigma_t]\right)\dot{\bar w}_t\\
&\quad+\tfrac12\nabla^3\phi(\bar w_t)[\dot\Sigma_t].
\end{align*}
This is an identity for the retained polynomial, not a bound on the derivative
of the Taylor remainder. Neglecting the covariance transport term and assuming
positive definiteness of the effective metric yields the proposed mirror
central flow. A rigorous tracking theorem for the original discrete dynamics
would additionally require control of the time-differentiated remainder and
of the discrete-to-continuous approximation.

\paragraph{Generalized eigenvalue envelope formula.}
For a simple eigenvalue $\lambda$ with $Hv=\lambda Mv$ and $v^\top Mv=1$,
differentiate the eigenvalue equation along an arbitrary direction $d$:
\[
DH[d]v+H\,Dv[d]=D\lambda[d]Mv+\lambda DM[d]v+\lambda M\,Dv[d].
\]
Multiplying by $v^\top$ cancels the eigenvector derivative terms and gives
$D\lambda[d]=v^\top(DH[d]-\lambda DM[d])v$. Thus
$\nabla\lambda=\nabla^3\mathcal L[v,v]-\lambda\nabla^3\phi[v,v]$,
and setting $\lambda=S_\phi=2/\eta$ yields the envelope formula used in
Section~\ref{sec:central_flow}. Holding $v$ fixed when differentiating the
local effective objective then gives its rank-one representation.

\begin{proof}[Proof of Proposition~\ref{prop:covariance_convergence}]
Let $K=\mathbb S_+^k$ with its Frobenius inner product and define
$T_c(X)=\Pi_K(X-cF(X))$. The characterization of Euclidean projection onto a
closed convex set states that $X=\Pi_K(Z)$ if and only if $X\in K$ and
$\langle Z-X,Y-X\rangle_F\le0$ for all $Y\in K$. Thus for $c>0$,
\[
X=T_c(X)\quad\Longleftrightarrow\quad
X\in K,\qquad \langle F(X),Y-X\rangle_F\ge0\quad\forall Y\in K.
\]
Taking $Y=0$ and $Y=2X$ gives $\langle F(X),X\rangle_F=0$. The remaining
inequality is $\langle F(X),Y\rangle_F\ge0$ for all $Y\in K$, equivalent to
$F(X)\succeq0$ by self-duality of the PSD cone. Conversely these conditions
imply the variational inequality. Therefore the fixed points are precisely
solutions of~\eqref{eq:X_covariance_ncp}.

If $X,Y\in\mathcal D$ both solve the complementarity problem, their variational
inequalities tested at one another yield
$\langle F(X)-F(Y),X-Y\rangle_F\le0$. Strong monotonicity then forces $X=Y$.
In particular, $T_c(X^\star)=X^\star$. Nonexpansiveness of Euclidean
projection onto $K$ gives, for every $X\in\mathcal D$,
\begin{align*}
\|T_c(X)-X^\star\|_F^2
&\le \|(X-X^\star)-c(F(X)-F(X^\star))\|_F^2\\
&=\|X-X^\star\|_F^2
-2c\langle X-X^\star,F(X)-F(X^\star)\rangle_F\\
&\quad+c^2\|F(X)-F(X^\star)\|_F^2\\
&\le (1-2c\mu+c^2L_F^2)\|X-X^\star\|_F^2.
\end{align*}
Let $\rho=\sqrt{1-2c\mu+c^2L_F^2}$. The stepsize restriction ensures
$0\le\rho<1$. Since $T_c(X)\in K$ and its distance to $X^\star$ is at most
$\rho R$, the iterates remain in $\mathcal D$ by induction. Iterating the
inequality gives~\eqref{eq:covariance_convergence_rate}.

Under the global assumptions, the same nonexpansiveness, strong monotonicity
and Lipschitz estimates applied to any $X,Y\in K$ give
\[
\|T_c(X)-T_c(Y)\|_F\le\rho\|X-Y\|_F.
\]
The positive definiteness assumption ensures that $F$ is well defined on $K$.
Since $K$ is closed in a finite-dimensional Euclidean space, it is complete,
and $T_c:K\to K$ is a contraction for $0<c<2\mu/L_F^2$.
The Banach fixed-point theorem therefore gives a unique fixed point, hence
a unique solution of~\eqref{eq:X_covariance_ncp}, without any prior existence
assumption. Iterating the contraction bound gives~\eqref{eq:covariance_convergence_rate}
for every $X^{(0)}\in K$.
\end{proof}

\begin{proof}[Proof of Proposition~\ref{prop:mirror_projection_linearized}]
The gradient of $\mathcal J_\Sigma$, with \(\Sigma\) held fixed, is
\[
\nabla\mathcal J_\Sigma(w)
=
\nabla\mathcal L(w)
+
\frac1\eta\nabla^3\phi(w)[\Sigma].
\]

Let \(DA_\eta(w)^*\) denote the adjoint of
the differential of \(A_\eta\), defined by
\begin{equation}
\label{eq:adjoint_gap}
\left\langle
DA_\eta(w)^*[\Gamma],d
\right\rangle
=
\left\langle
\Gamma,DA_\eta(w)[d]
\right\rangle_F
\end{equation}
for every symmetric \(\Gamma\) and every \(d\in\mathbb R^d\). Since
\[
A_\eta
=
\frac2\eta\nabla^2\phi-\nabla^2\mathcal L,
\]
we have
\begin{equation}
\label{eq:adjoint_gap_explicit}
DA_\eta(w)^*[\Sigma]
=
\frac2\eta\nabla^3\phi(w)[\Sigma]
-
\nabla^3\mathcal L(w)[\Sigma].
\end{equation}

Within this approximation, the mirror central flow can therefore be written as
\begin{equation}
\label{eq:projection_reaction_form}
\dot{\bar w}
=
v_\Sigma(\bar w)
+
\frac{\eta}{2}
\overline M_\Sigma(\bar w)^{-1}
DA_\eta(\bar w)^*[\Sigma].
\end{equation}

Fix $w=\bar w$ and the covariance $\Sigma=UXU^\top$, where $U$ has orthonormal
columns spanning $\mathcal U(w)$ and $X\succeq0$. Write $B[d]=U^\top
DA_\eta(w)[d]U$, so $\mathcal K_w=\{d:B[d]\succeq0\}$. The problem
~\eqref{eq:mirror_projection_problem} is a strictly convex quadratic problem
with a linear semidefinite constraint. Its Lagrangian for multiplier
$Y\succeq0$ is
\[
\ell(d,Y)=\tfrac12\|d-v_\Sigma\|_{\overline M_\Sigma}^2
-\langle Y,B[d]\rangle_F.
\]
Using the adjoint relation, its stationarity condition is
\[
\overline M_\Sigma(d-v_\Sigma)=DA_\eta(w)^*[UYU^\top].
\]
Set $Y=\eta X/2$. Equation~\eqref{eq:projection_reaction_form} then gives
stationarity at $d=\dot{\bar w}$. The covariance closure gives primal and dual
feasibility and complementarity: $B[d]\succeq0$, $Y\succeq0$ and
$\langle Y,B[d]\rangle_F=0$. To see sufficiency directly, for any feasible
$e$ we have
\begin{align*}
\tfrac12\|e-v_\Sigma\|_{\overline M_\Sigma}^2
-\tfrac12\|d-v_\Sigma\|_{\overline M_\Sigma}^2
&=\tfrac12\|e-d\|_{\overline M_\Sigma}^2
+\langle Y,B[e]-B[d]\rangle_F\\
&\ge\tfrac12\|e-d\|_{\overline M_\Sigma}^2.
\end{align*}
The last inequality uses positivity and complementarity. Since
$\overline M_\Sigma\succ0$, equality of objective values implies $e=d$.
This establishes the unique projection and the lifted multiplier
$UYU^\top=\eta\Sigma/2$.
\end{proof}

\begin{proof}[Proof of Corollary~\ref{cor:mirror_projection_tangent}]
Write $A=A_\eta(w)\succeq0$ and $B[d]=U^\top DA_\eta(w)[d]U$. The tangent
cone is understood in the contingent sense. If $d$ belongs to this cone,
there exist $t_n\downarrow0$ and $d_n\to d$ with $A_\eta(w+t_nd_n)\succeq0$.
Restricting this inequality to $\ker A$, dividing by $t_n$, and passing to the
limit gives $B[d]\succeq0$. Thus $T_w\mathcal S_{\phi,\eta}\subseteq\mathcal K_w$.

Conversely, suppose the stated strict-direction condition holds and let
$d\in\mathcal K_w$. For every $\epsilon>0$, $d_\epsilon=d+\epsilon h$ satisfies
$B[d_\epsilon]\succ0$. In an orthonormal basis splitting $\ker A$ from its
orthogonal complement, the expansion of $A_\eta(w+td_\epsilon)$ has block form
\[
\begin{pmatrix}
tB[d_\epsilon]+o(t)&O(t)\\
O(t)&A_++O(t)
\end{pmatrix},
\qquad A_+\succ0.
\]
For sufficiently small positive $t$, the lower-right block is positive
 definite and the Schur complement of that block is
$tB[d_\epsilon]+o(t)-O(t^2)\succ0$. If the complement is trivial, positivity
follows directly from the upper-left block. Hence $w+td_\epsilon$ is feasible
for small $t$, so $d_\epsilon$ is a tangent direction. Passing to the limit
$\epsilon\downarrow0$ (the contingent cone is closed) gives
$d\in T_w\mathcal S_{\phi,\eta}$. This proves equality under the sufficient
constraint qualification stated in the corollary (or under the standard
Robinson condition, which gives the same tangent-cone formula).
Substituting this equality into Proposition~\ref{prop:mirror_projection_linearized}
proves~\eqref{eq:mirror_projection_tangent}.
\end{proof}

\paragraph{The case of a simple eigenvalue.}

The projection becomes especially transparent when a single generalized eigenvalue is active. Suppose $S_\phi(w)=2/\eta$ is simple, $\nabla S_\phi(w)\ne0$, and $\Sigma=qvv^\top$ with $v^\top M(w)v=1$ and $q\ge0$. By the generalized eigenvalue envelope formula, $v^\top DA_\eta(w)[d]v=-\langle\nabla S_\phi(w),d\rangle$. Then
\begin{equation}
\label{eq:rankone_tangent_halfspace}
\mathcal K_w=\{d:\langle\nabla S_\phi(w),d\rangle\le0\}.
\end{equation}
Write $\overline M_q=\overline M_{qvv^\top}$ and $v_q=v_{qvv^\top}$. The projection and the corresponding self-consistency relation are
\begin{equation}
\label{eq:rankone_projection_explicit}
\dot{\bar w}
=
v_q
-
\frac{
\left[
\left\langle\nabla S_\phi,v_q\right\rangle
\right]_+
}{
\left\|\nabla S_\phi\right\|^2_{\overline M_q^{-1}}
}
\overline M_q^{-1}\nabla S_\phi .
\end{equation}
\begin{equation}
\label{eq:rankone_q_projection}
q
=
\frac{2}{\eta}
\frac{
\left[
\left\langle\nabla S_\phi,v_q\right\rangle
\right]_+
}{
\left\|\nabla S_\phi\right\|^2_{\overline M_q^{-1}}
}.
\end{equation}

Unlike the corresponding Euclidean expression, this is generally not a
closed-form formula for \(q\): both \(v_q\) and \(\overline M_q\) depend on
\(q\) itself. This implicitness is another manifestation of the feedback
between oscillation amplitude and descent geometry.
Equation~\eqref{eq:rankone_projection_explicit} makes the role of the familiar
sharpness penalty particularly clear. In the simple-eigenvalue regime, the
term proportional to \(\nabla S_\phi\) is precisely the normal reaction
required to prevent the unconstrained slow flow from increasing
\(S_\phi\) beyond \(2/\eta\). Thus the ``implicit sharpness regularization''
and the projection interpretation are two descriptions of the same
self-stabilizing force.

\paragraph{Derivation of the rank-one projection formulas.}
Let $n=\nabla S_\phi(w)\ne0$ and $Q=\overline M_q\succ0$.
Minimize $\tfrac12(d-v_q)^\top Q(d-v_q)$ subject to $n^\top d\le0$.
Stationarity gives $d=v_q-\lambda Q^{-1}n$ for $\lambda\ge0$; feasibility
and complementary slackness imply
\[
\lambda=\frac{[n^\top v_q]_+}{n^\top Q^{-1}n}.
\]
This yields~\eqref{eq:rankone_projection_explicit}. Because
$DA_\eta(w)^*[qvv^\top]=-q n$ by the envelope formula, the reaction term in
~\eqref{eq:projection_reaction_form} is $-\eta q Q^{-1}n/2$. Comparing their coefficients along the nonzero vector $Q^{-1}n$ gives $\lambda=\eta q/2$, hence
~\eqref{eq:rankone_q_projection}. The result is conditional on a covariance
satisfying the closure and does not establish existence of that covariance.

\bibliographystyle{plainnat}
\bibliography{mirror_eos_refs}

\end{document}